%% file: iclr2027_conference.tex
\documentclass{article} 
\usepackage{iclr2027_conference,times}

\input{math_commands.tex}

\usepackage[skins,breakable]{tcolorbox}
\usepackage{comment}
\usepackage{url}
\usepackage{graphicx}
\usepackage{float}
\usepackage{amssymb}
\usepackage{amsmath}
\usepackage{xcolor}
\usepackage{booktabs}
\usepackage{enumitem}
\usepackage{fvextra}
\usepackage{xspace}
\usepackage{hyperref}
\hypersetup{hidelinks}
\newcommand{\name}{\textsc{LoopRL}\xspace}

\title{Learning to Scale at Test Time: RL from LLM Feedback Loops }

\author{\textbf{Hong Lu}\thanks{Equal Contribution.}\ \ $^{1,2}$, 
    \textbf{Tinghong Chen}$^{*}$$^{1,2,3}$, 
    \textbf{Jiazheng Li}$^{1,2}$, 
    \textbf{Shusheng Xu}$^{3}$, 
    \textbf{Tongkai Yang}$^{3}$,\\
    \textbf{Hongzhou Lin}\thanks{Equal Advising.}\ \ $^{4}$, 
    \textbf{Jingzhao Zhang}$^\dagger$$^{1,2}$\\
$^1$Tsinghua University, $^2$Shanghai Qi Zhi Institute, $^3$Ant Group, $^4$Amazon
}

\iclrfinalcopy 
\begin{document}

\maketitle
\pagestyle{plain} 

\begin{abstract}

Test-time scaling improves large language model reasoning by allowing models to explore, revise, and aggregate multiple attempts. Reinforcement learning (RL) offers a way to develop these capabilities, but training on extensive interaction trajectories can be costly, and the value of different training data remains poorly understood. In this work, we investigate how to select useful RL contexts and learn from offline solution attempts and feedback.
We construct a dataset of 200K offline trajectories by iteratively generating solutions and feedback for 6K mathematics problems.  Through extensive post-training experiments on this dataset, we identify how solution diversity and loop count affect the usefulness of RL contexts, and show that training on a single solution-feedback pair transfers effectively to multi-branch aggregation at inference.
To put these findings into practice, we select trajectories from the latest revision round that satisfy accuracy and diversity constraints for each problem. Using these selected data, we train Qwen3.5-4B without additional supervised fine-tuning, achieving 82.5\% accuracy on IMO-AnswerBench with test-time scaling, surpassing DeepSeek-Math-V2 (75.8\%) and Gemini Deep Think (IMO Gold, 80.0\%). Our trained Qwen3-4B model also matches QED-Nano's accuracy \citep{qednano} with approximately half the inference compute.

\end{abstract}

\section{Introduction}

Test-time scaling improves reasoning by allowing a language model to revisit its work: it can sample multiple attempts, critique previous solutions, revise sequentially over loops, or aggregate complementary reasoning paths. These strategies can substantially improve accuracy without changing the underlying model weights \citep{s1, scalingagents, refining}.
Recent systems such as RSA \citep{rsa}, reasoning cache \citep{reasoningcache}, and QED-Nano \citep{qednano} further show that small models can benefit from long-horizon inference scaffolds that repeatedly summarize, revise, and combine intermediate work.

However, test-time scaling greatly increases rollout cost and length. QED-Nano \citep{qednano} reports an increase in average token usage on IMO-ProofBench from 93.7K for single-turn inference to 2.05M with the RSA scaffold, an approximately $22\times$ increase.
Therefore, training on these contexts requires careful design to improve efficiency. One approach is to carefully assign and shape reward across loops and branches of collected trajectories \citep{mtgrpo, bpo, tcpo}. 
This provides multiple targeted learning signals from each collected trajectory, helping the policy reinforce useful revisions and reasoning choices.

Another line of work studies sampling strategies to reuse offline data for higher sample efficiency. 
LUFFY \citep{luffy} combines off-policy demonstrations with on-policy rollouts through a mixed policy objective.
ExGRPO \citep{exgrpo} retains and prioritizes past rollouts according to correctness and entropy. 
PrefixRL \citep{prefixrl} shows that offline prefixes of successful reasoning traces can make difficult problems learnable. 
These results suggest that previously generated reasoning trajectories from orchestrated agents can be reused to support RL.

In this work, we take a step forward to understand when and how offline data with feedback loops can help LLMs via reinforcement learning.  To this end, we first construct a dataset that can simulate various orchestration topologies. We collect approximately 200K rollout trajectories on 6,000 verifiable mathematics problems using Qwen3-4B-Thinking-2507 as the solver and Qwen3-235B-A22B-Thinking-2507 as the feedback provider. In each loop, the solver generates candidate solutions, and the feedback provider critiques them to guide the next loop. We use the recorded solution attempts and feedback as RL contexts. Therefore, we can rearrange them into contexts for revision and aggregation, without collecting a corresponding supervised response for every arrangement. This enables simulating multiple orchestration topologies, and allowing us to systematically study the principles for efficient RL training over looped data with different connections.

Our main contribution is the systematic empirical study in Section~\ref{sec:data_study}. Through over 100 RL runs, we ablate over how trajectory accuracy, diversity, topology, and loop count can change post-training performance. Our experiments with Qwen3-4B-Thinking-2507 establish three findings:
\begin{itemize}[leftmargin=8pt]
\item \textbf{Answer diversity helps identify useful RL contexts.} Among all-incorrect prompts, ones that generate multiple answers are better than ones that have a single wrong answer.
\item \textbf{Later-loop trajectories provide more useful training data.} After matching the rollout accuracy distribution and answer diversity distribution, training on later-loop trajectories improves accuracy.
\item \textbf{Training on single-loop data can transfer to aggregation inference.} Training on one later-loop solution--feedback pair outperforms the aggregated contexts, so matching the inference topology is not necessary. 
\end{itemize}

\begin{figure}[t]
    \centering
    \includegraphics[width=0.9\linewidth]{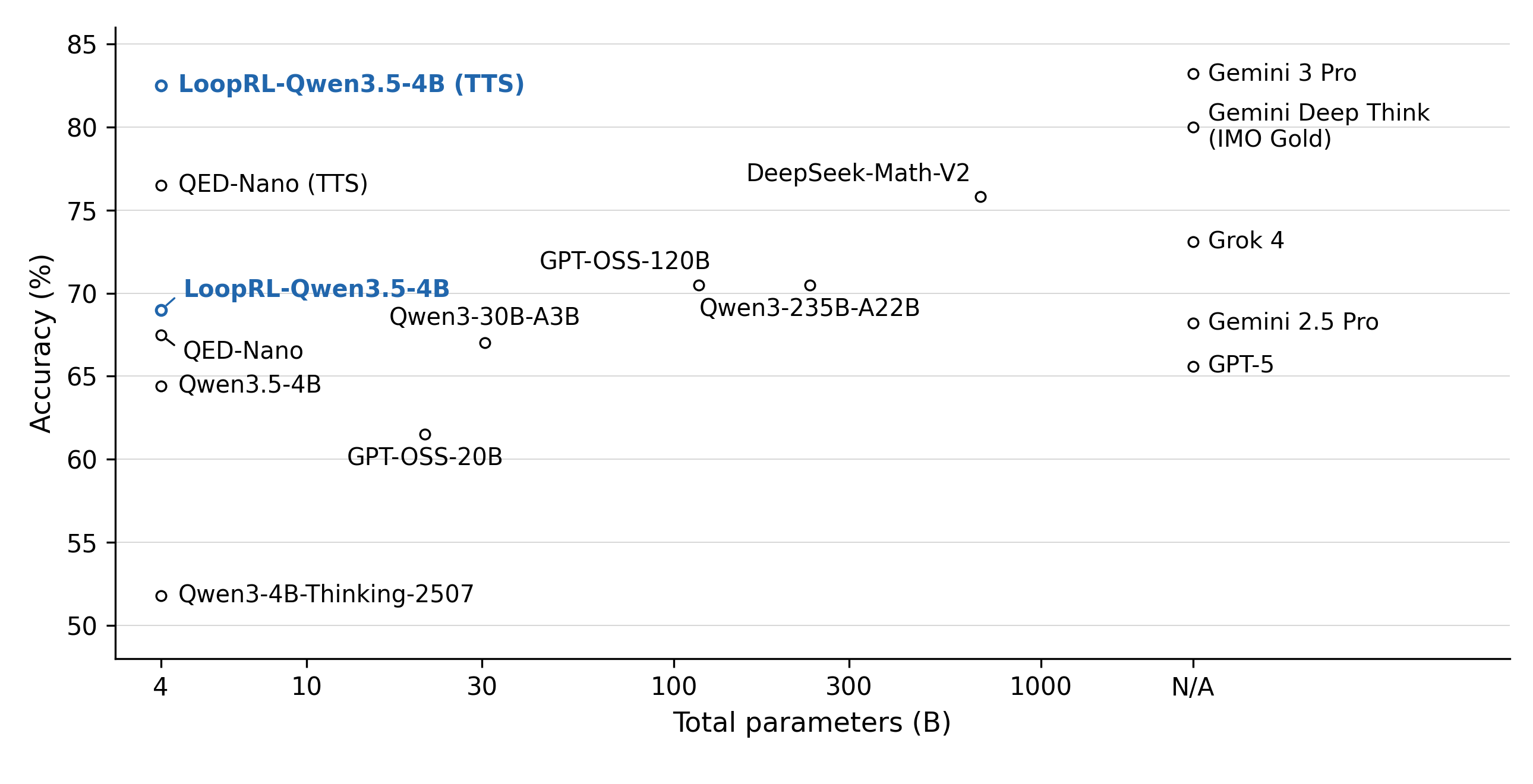}
    \caption{\textbf{IMO-AnswerBench accuracy versus model size.} \name-Qwen3.5-4B achieves higher accuracy than other 4B models and several substantially larger models;  ``TTS'' denotes its performance with test-time scaffold.}
    \label{fig:introduction_model_comparison}
\end{figure}

We put these findings into practice in Section~\ref{sec:scaling} with a simple data selection method called \name: choose the latest loop trajectory for each problem subject to bounds on accuracy and answer diversity.
With test-time scaling, \name-Qwen3.5-4B achieves $82.5\%$ on IMO-AnswerBench (Figure~\ref{fig:introduction_model_comparison}), exceeding the reported scores of much larger models,  including Gemini Deep Think (IMO Gold) ($80.0\%$) and the 685B DeepSeek-Math-V2 ($75.8\%$), and approaches Gemini 3 Pro ($83.2\%$). Moreover, \name-Qwen3.5-4B achieves 67.0\% on Apex Shortlist \citep{dekoninck2026beyond}, compared with Gemini 3 Pro's 66.5\% (Appendix~\ref{app:apex}).

\name improves both training and inference efficiency by reaching comparable performance with less training data and fewer inference tokens. We apply GRPO directly without an additional SFT stage; the RL stage of \name-Qwen3-4B takes 1,632 H200 GPU-hours, compared with QED-Nano's reported 9,216 H100 GPU-hours \citep{qednano}.
At inference, \name-Qwen3-4B matches QED-Nano's impressive accuracy on IMO-AnswerBench using nearly half the compute.

\section{Loop Dataset Construction}

\begin{figure}[htbp]
    \centering
    \includegraphics[width=0.9\linewidth]{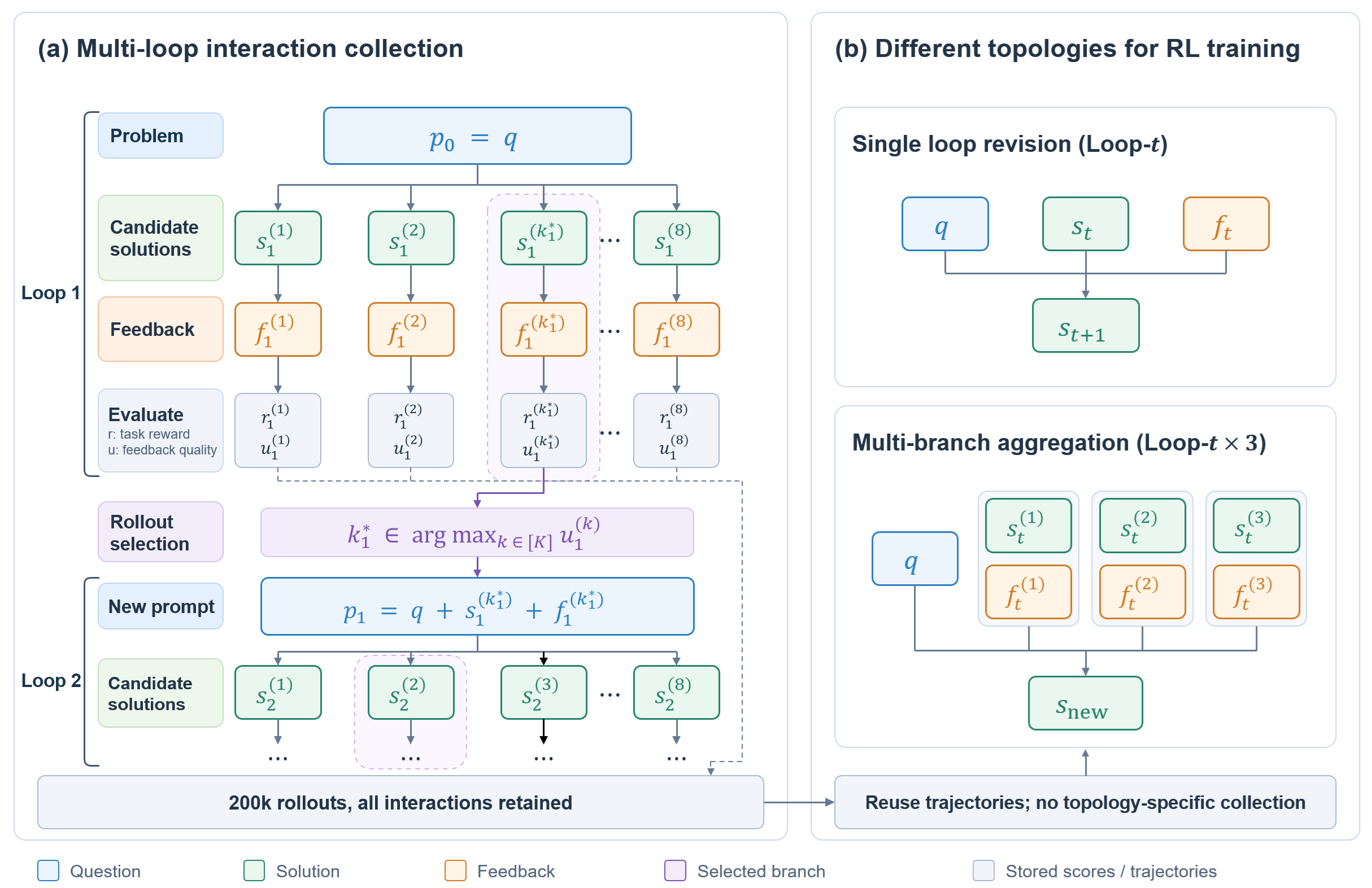}
    \caption{\textbf{Multi-loop interaction collection and construction of different training topologies.} (a) Starting from a problem $q$, each loop samples $K=8$ candidate solutions $s$, generates feedback $f$ for each solution, and records its task reward $r$ and feedback-quality score $u$. The solution--feedback pair with the highest quality, highlighted in purple, is combined with the problem to form the next-loop prompt. Only the selected branch is expanded, while all candidate interactions are retained. (b) The stored records are reused to construct different topologies of RL contexts: the top figure uses a single solution--feedback pair, whereas the bottom one combines three pairs.}
    \label{fig:dataset}
\end{figure}

\subsection{Multi-loop Interaction Generation}

At inference time, a solver can refine its solutions through multiple feedback loops, producing a range of intermediate contexts. To identify which of these contexts are most beneficial for RL training, we construct a dataset from a shared collection of offline interactions to systematically study various data selection choices.

We start by selecting 6K verifiable problems in Nemotron-Math-v2. For every problem, we generate a branching interaction trajectory (Figure~\ref{fig:dataset}a). 
Qwen3-4B-Thinking-2507 samples $K=8$ candidate solutions at each loop, starting with only the original problem as input.
Qwen3-235B-A22B-Thinking-2507 then provides feedback on each candidate given the problem and that solution.
We score each feedback using a feedback-quality evaluator $\mathcal{J}$ and select the branch with the highest feedback-quality score for further expansion:
\begin{equation}
    u_t^{(k)} = \mathcal{J}\bigl(q,s_t^{(k)},f_t^{(k)}\bigr),
    \qquad
    k_t^\star \in \arg\max_{k\in[K]} u_t^{(k)}.
    \label{eq:feedback_selection}
\end{equation}
where $s_t^{(k)}$ and $f_t^{(k)}$ denote the $k$-th solution and feedback at loop $t$.
We combine the original problem with the selected solution $s_t^{(k_t^\star)}$ and its feedback $f_t^{(k_t^\star)}$ to form the prompt for the next loop.

Since we perform rollout selection at each loop, choosing exactly one candidate solution and its associated feedback to continue the rollout (purple branch in Figure~\ref{fig:dataset}(a)), the resulting structure can be viewed as a sparse tree: each expanded state has $K$ stored children, but only one child is recursively expanded. 
Consequently, the amount of stored data grows linearly with loop count.

\subsection{Constructing RL Contexts}

\label{sec:training_contexts}

We use the problem together with recorded solution attempts and feedback as RL contexts.
The stored interactions serve as conditioning information, not supervised targets to imitate: the context is collected offline, while the response used for optimization is sampled on-policy.
This separation allows us to provide contexts to the model under different orchestration topologies.

Following our experimental convention, \textsc{Loop-0} uses only the problem; \textsc{Loop-1} through \textsc{Loop-4} each add one complete stored solution and its associated feedback, using the pair selected by feedback quality at the indicated collection loop, as shown in Figure~\ref{fig:dataset}b.
For example, \textsc{Loop-2} contains the solution and feedback generated at collection loop 2.

We also construct inputs containing multiple pairs. \textsc{Loop-$t\times$3} concatenates three distinct candidate pairs from collection loop $t$ of the same problem, giving the model parallel alternatives to combine (Figure~\ref{fig:dataset}b).
Furthermore, trajectories can also be combined across depths, as \textsc{Loop-1+2+3} concatenates one pair from each of loops 1, 2, and 3 as RL context.

During RL, the stored context is fixed and the current policy samples fresh solutions from it.
A final-answer verifier checks each new solution against the reference answer and assigns reward 1 if correct and 0 otherwise; policy optimization uses these newly generated solutions and rewards.
The stored attempts and feedback serve as conditioning information.
Consequently, we can train on rearranged contexts without first collecting a supervised target for each arrangement.

\section{What Makes Good Post-training Data for Test-Time Scaling?}
\label{sec:data_study}

\subsection{Experimental Setup}
\label{sec:experimental_setup}

\paragraph{Training.}
We initialize every policy from Qwen3-4B-Thinking-2507 and optimize it with GRPO \citep{grpo}. Each prompt generates a group of 8 rollouts, and each rollout contains only one solution. We use a learning rate of $3\times 10^{-6}$, a rollout temperature of $1.0$, and a maximum response length of 40,000 tokens. 
The compared runs use the same optimization settings and differ in the offline contexts supplied to the policy.
The eight rollouts in a GRPO group are generated during training; they are separate from the stored candidates used to assemble the input.

\paragraph{Two evaluation topologies.}
We use \emph{sequential refinement} on HMMT Nov 2025, HMMT Feb 2026, and AIME 2026, with a maximum response length of 60,000 tokens, and \emph{multi-branch aggregation} on the 400 problems in IMO-AnswerBench \citep{imobench}, with a maximum response length of 100,000 tokens.
In both, the evaluated model generates solutions and its own feedback: each feedback call receives only the problem and the solution being critiqued.
The reference answer is used only for scoring and is not supplied to solution or feedback calls.

\paragraph{Sequential refinement: one preceding pair per new solution.}
Each sampled chain begins with a solution generated from the problem alone.
The model then critiques that solution and receives the original problem, its latest solution, and the corresponding feedback as input for a new solution.
Each subsequent round repeats this process using only the immediately preceding pair, and separate chains advance independently.
At inference loop 3, a chain has produced an initial solution followed by three revisions.

\paragraph{Multi-branch aggregation: three preceding pairs per new solution.}
At loop 0, the model independently samples eight solutions from the problem and critiques each one, producing a pool of eight solution--feedback pairs.
To generate the next loop, we construct eight new inputs, each containing the original problem and three pairs randomly sampled from the preceding pool.
The three pairs within an input are distinct, and the subset is sampled independently for each new input, so different inputs can share pairs.
The model generates one new solution from each input, then critiques the eight new solutions to form the next pool.
Thus the pool retains eight branches at every loop, and the inputs for a new loop are assembled entirely from the preceding loop.
This feedback-based aggregation procedure follows the recursive aggregation structure of RSA \citep{rsa}.

\paragraph{Scores and reporting conventions.}
Accuracy is the percentage of evaluated solution candidates whose final answers are correct at the reported inference loop.
For IMO-AnswerBench, this averages candidate correctness across eight solutions per problem; it does not require choosing one solution from the pool. In this section, all controlled comparisons report inference loop 3.

\paragraph{Avoid data leakage.} For our dataset construction, the source dataset was released no later than December 2025.
Our evaluation benchmarks date from late 2025 or 2026; in particular, HMMT Feb 2026 and AIME 2026 postdate these training resources.
This temporal separation avoids the risk of data leakage  for these two benchmarks.

\subsection{Answer Diversity Identifies Useful Failure States}
\label{sec:diversity}

\begin{figure}[t]
    \centering
    \includegraphics[width=0.9\linewidth]{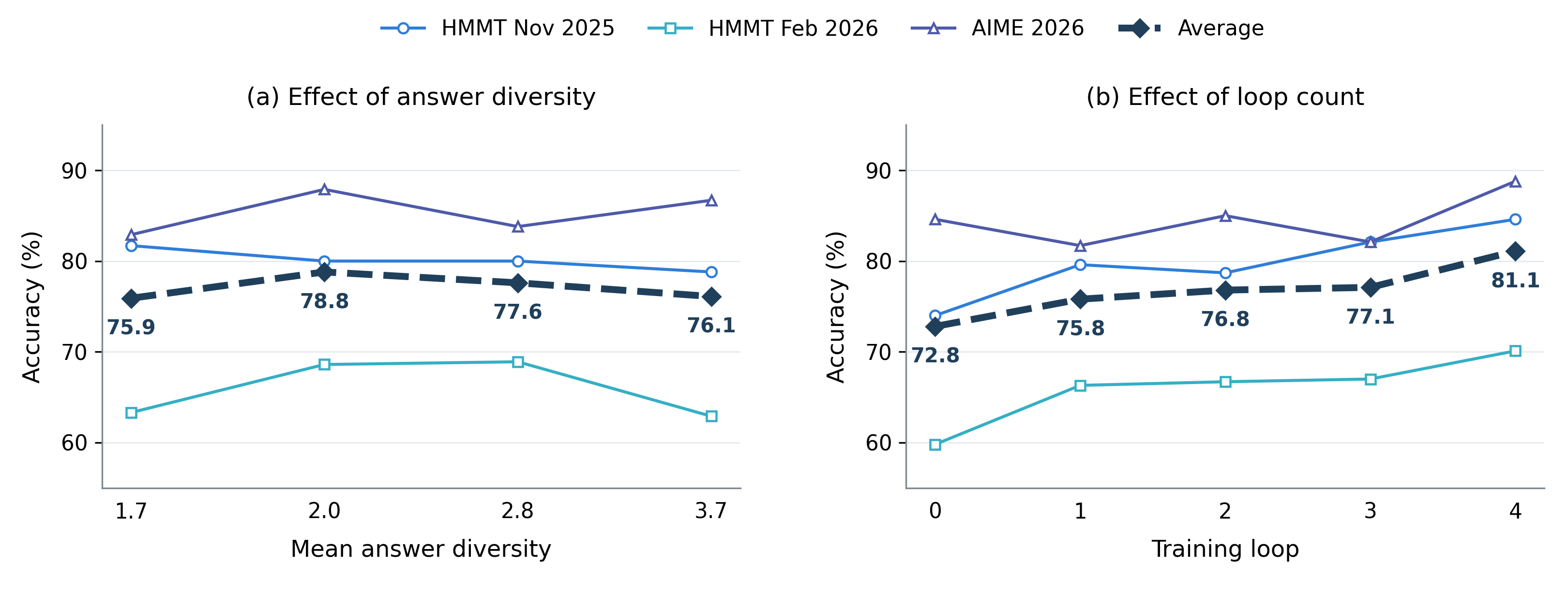}
    \caption{\textbf{Effects of answer diversity and loop count on RL performance.} 
    Answer diversity counts distinct canonicalized final answers among eight stored solutions per prompt. 
    (a) Training on prompts with the same accuracy distributions and different mean answer diversities. 
    (b) Training on \textsc{Loop-0} through \textsc{Loop-4} with matched offline rollout accuracy and answer diversity distributions. 
    \textsc{Loop-0} uses problem-only prompts for training, while \textsc{Loop-1} through \textsc{Loop-4} concatenate each problem with a solution--feedback pair from the indicated collection loop, following Section~\ref{sec:training_contexts}.
    Each curve reports accuracy (\%) for HMMT Nov 2025, HMMT Feb 2026, AIME 2026, and their average, at inference loop 3.}
    \label{fig:diversity_loop_depth}
\end{figure}

Since prompts with zero rollout accuracy may still become useful for training as the policy improves \citep{greso,hive}, we conduct a fine-grained study of their answer diversity.
We measure diversity as the number of distinct final answers among eight sampled solutions. 
For a prompt $p_t$, let $\{s_{t+1}^{(k)}\}_{k=1}^{K}$ be its candidate solutions sampled by the offline rollout policy. We define its accuracy as
\begin{equation}
    A(p_t) = \frac{1}{K} \sum_{k=1}^{K} \mathcal{V}\!\left(q,s_{t+1}^{(k)}\right),
\end{equation}
where $\mathcal{V}$ is a final-answer verifier, returning $1$ if the answer is correct and $0$ otherwise, and its answer diversity as
\begin{equation}
    D(p_t) = \left| \left\{ \operatorname{canon} \bigl(\operatorname{Ans}(s_{t+1}^{(k)}) \bigr) : k\in[K] \right\} \right|.
\end{equation}
Both statistics are computed from the eight offline continuations generated conditioned on the given context. Here, diversity is computed over canonicalized final answers rather than raw response strings, so that superficial formatting or wording differences are not counted as distinct answers. For example, $0.5$ and $1/2$ are treated as the same answer.

Among prompts with zero accuracy, a diversity of one means that all eight sampled solutions repeat the same wrong answer, suggesting collapse to a single erroneous answer mode and limited exploration of alternative answers. We hypothesize that prompts with multiple answers (i.e., $D>1$), even when all are incorrect, provide more useful contexts for RL.

\paragraph{Answer diversity identifies useful failure trajectories.}
To test this hypothesis, we construct two subsets from the stored interaction records with zero accuracy and answer diversities of $1$ and $2$.
Training on the first obtains $75.0\%$ mean accuracy across HMMT Nov 2025, HMMT Feb 2026 and AIME 2026.
Training on the second reaches $79.8\%$, a gain of $4.8$ percentage points. 
Thus, diversity distinguishes the subsequent training value of prompts that accuracy alone cannot separate, supporting the retention of some zero accuracy prompts. 
These results suggest keeping all incorrect prompts with multiple answers and removing those that repeat a single wrong answer.

\paragraph{The effect of diversity at the same accuracy distribution.}

Having established that diversity matters among all incorrect prompts, we next examine its effect when the training subsets contain a range of prompt accuracies. 
We match their prompt accuracy distributions and vary their mean answer diversity (details can be found in Appendix~\ref{app:acc_for_div}). 
The values $1.7$, $2.0$, $2.8$, and $3.7$ denote the average of diversity across prompts in each subset.
As shown in Figure~\ref{fig:diversity_loop_depth}a, the four subsets obtain mean accuracies of $75.9\%$, $78.8\%$, $77.6\%$, and $76.1\%$, respectively. 
Mean accuracy across the three benchmarks improves as diversity rises from $1.7$ to $2.0$, but declines with further increases. 
Higher diversity therefore does not consistently yield better training data, even after accuracy is controlled.

\paragraph{Implications for data selection.}
These results motivate retaining prompts with multiple answers. In the following experiments, we remove prompts $p$ whose sampled solutions are all correct ($A(p)=1$) or all yield the same final answer ($D(p)=1$).
Our primary dataset therefore is
 \begin{equation}
     \mathcal{P}_{\mathrm{train}} = \left\{ p: A(p)<1\ \text{and}\ D(p)>1 \right\}.
     \label{eq:prompt_filter}
 \end{equation}
Excluding prompts with $A(p)=1$ is motivated by the lack of reward contrast in uniformly correct rollout groups \citep{dapo}, and our experiments support excluding those whose samples all repeat the same wrong answer ($A(p)=0$ and $D(p)=1$).

\subsection{Later-Loop Contexts Consistently Improve RL Performance}
\label{sec:loop_ablation}

Beyond accuracy and answer diversity, feedback loops offer a natural ladder of training contexts, from early solution attempts to later revisions informed by repeated feedback. This ordering allows us to study whether later loops are better contexts for RL.
PrefixRL \citep{prefixrl} and QuestA \citep{questa} show that conditioning on prefixes of successful traces can adjust problem difficulty and strengthen the learning signal in RL.
Since data from different loops may also differ in accuracy and diversity, we match the loop-specific training subsets on rollout accuracy distribution and answer diversity distribution before comparing loop count. Detailed accuracy and diversity distributions can be found in Appendix~\ref{app:distributions}. 

Figure~\ref{fig:diversity_loop_depth}b shows a consistent improvement as training data are drawn from later loops.
Problem-only training (\textsc{Loop-0}) achieves $72.8\%$ mean accuracy across the three main benchmarks.
Accuracy rises to $75.8\%$, $76.8\%$, $77.1\%$, and $81.1\%$ for \textsc{Loop-1} through \textsc{Loop-4}, respectively.
The best result, obtained with \textsc{Loop-4}, exceeds problem-only training by $8.3$ percentage points.

The advantage of later-loop trajectories persists after matching rollout accuracy and answer diversity, suggesting that these aggregate statistics do not fully capture a state's training value.
One possible explanation is that later-loop trajectories contain more instances of reflection on earlier reasoning, providing useful context for learning further revisions.
These results support considering loop count alongside accuracy and diversity when selecting offline training data.

\subsection{Single-Pair Training Supports Multi-Branch Aggregation Inference}

The preceding experiments show that later-loop trajectories provide more useful training signals.
We next study how to organize these contexts into training prompts. 
RSA includes aggregation prompts during training to match the form of its inference inputs \citep{rsa}.
We examine whether such topology alignment is necessary.

We group the four configurations in Table~\ref{tab:topology} into two categories, following Section~\ref{sec:training_contexts}.
\emph{Single-pair contexts} combine the problem with one solution--feedback pair from collection loop 2 (\textsc{Loop-2}) or loop 4 (\textsc{Loop-4}).
\emph{Aggregation contexts} combine the problem with three pairs: parallel candidates from loop 2 (\textsc{Loop-2$\times$3}), or successive pairs from loops 1, 2, and 3 (\textsc{Loop-1+2+3}).
We evaluate every trained policy under two inference topologies (Section~\ref{sec:experimental_setup}): \emph{sequential refinement} on the three HMMT/AIME benchmarks and \emph{multi-branch aggregation} on IMO-AnswerBench.

Table~\ref{tab:topology} shows that aggregating more pairs does not consistently improve performance on either evaluation.
At a fixed loop count, adding two parallel pairs reduces the four-benchmark average from $75.4\%$ to $73.8\%$.
On IMO-AnswerBench, whose inference inputs contain three pairs, \textsc{Loop-2$\times$3} reaches $70.5\%$, compared with $71.1\%$ for single-pair \textsc{Loop-2}.
Using successive pairs in \textsc{Loop-1+2+3} yields $71.9\%$ on IMO-AnswerBench and a $75.1\%$ four-benchmark average.
Single-pair \textsc{Loop-4} achieves the highest reported score on each benchmark and the highest average, $78.9\%$; its IMO-AnswerBench score of $72.0\%$ is close to that of \textsc{Loop-1+2+3}.

These comparisons show that matching the topologies in training and inference is not necessary for effective aggregation.
A single pair from a later collection loop supports both sequential refinement and multi-branch inference, motivating its use in our final training dataset.

\begin{table}[t]
    \centering
    \caption{\textbf{Training context and performance across different inference topologies.} 
    All training contexts include the original problem. Single-pair contexts (\textsc{Loop-2} and \textsc{Loop-4}) add one solution--feedback pair from the indicated collection loop; Aggregation contexts add three pairs, drawn either from loop 2 (\textsc{Loop-2$\times$3}) or one each from loops 1, 2, and 3 of the same problem (\textsc{Loop-1+2+3}).
    Scores are accuracies (\%) at inference loop 3. At inference, HMMT Nov 2025, HMMT Feb 2026, and AIME 2026 apply sequential refinement, where each new solution is revised from one preceding pair per loop; IMO-AnswerBench applies aggregation, which uses eight candidate solutions per loop and three preceding pairs to generate each new candidate. Average is the mean of all four benchmark scores.}  
    \label{tab:topology}
    \begin{tabular}{lccccc}
        \toprule
        & \multicolumn{3}{c}{Sequential refinement} & Aggregation & \\
        \cmidrule(lr){2-4}\cmidrule(lr){5-5}
        Training context & HMMT25Nov & HMMT26Feb & AIME26 & IMO-AnswerBench & Avg. \\
        \midrule
        \multicolumn{6}{l}{\emph{Single-pair contexts}} \\
        \textsc{Loop-2} & $78.7$ & $66.7$ & $85.0$ & $71.1$ & $75.4$ \\
        \textsc{Loop-4} & $\mathbf{84.6}$ & $\mathbf{70.1}$ & $\mathbf{88.8}$ & $\mathbf{72.0}$ & $\mathbf{78.9}$ \\
        \addlinespace
        \multicolumn{6}{l}{\emph{Aggregation contexts}} \\
        \textsc{Loop-2$\times$3} & $74.2$ & $65.2$ & $85.4$ & $70.5$ & $73.8$ \\
        \textsc{Loop-1+2+3} & $78.3$ & $65.9$ & $84.2$ & $71.9$ & $75.1$ \\
        \bottomrule
    \end{tabular}
\end{table}

\section{Putting into Practice: Training for Test-Time Scaling}
\label{sec:scaling}

Building on the controlled study in Section~\ref{sec:data_study}, we now combine its findings into a practical training recipe and demonstrate its performance with extended test-time scaling.
We favor later-loop trajectories with moderate answer diversity and train on single solution--feedback pairs.
We apply this recipe to Qwen3-4B-Thinking-2507 and Qwen3.5-4B using the same selected data, and evaluate accuracy and inference efficiency over additional inference loops.

\subsection{Dataset Construction}

Our controlled experiments show that later-loop trajectories provide more useful RL contexts.
We combine this preference with selection based on both statistics: a context is eligible if its rollout accuracy satisfies $A\leq 0.5$ motivated by previous works~\citep{questa, toshniwal2026learning} and its answer diversity satisfies $1<D\leq 4$, further restricting the prompt pool in Equation~\ref{eq:prompt_filter}.
Applying these criteria only at the latest loop would exclude an entire problem whenever its final-loop context fails the filters, even if an earlier context meets them.
Our goal is to retain as many distinct problems as these criteria allow, while preferring later-loop contexts.

Therefore, we first retain prompts that satisfy these criteria  from loop 4, then consider loop 3 only for problems not yet retained, and repeat this process for loops 2 and 1.
Each problem contributes at most one prompt, drawn from its latest eligible loop; problems with no eligible context in any of the four loops are excluded.

Formally, let $p_t(q)$ denote the \textsc{Loop-$t$} context for problem $q$. Its eligible loop indices are
\begin{equation}
    \mathcal{T}(q) = \left\{t\in\{1,2,3,4\}:A(p_t(q))\leq 0.5, 1<D(p_t(q))\leq 4\right\}.
\end{equation}
For every problem with at least one eligible state, we select
\begin{equation}
    t^\star(q)=\max\mathcal{T}(q), \qquad\mathcal{P}_{\mathrm{selected}}=\left\{p_{t^\star(q)}(q):\mathcal{T}(q)\neq\varnothing\right\}.
\end{equation}

This procedure favors later interaction contexts while retaining earlier ones when the later ones fail the selection criteria.
The resulting dataset contains only 5.2K prompts, and combines the benefits of loop count with remaining accuracy headroom and a bounded range of answer diversity.

\subsection{Training Dynamics}

\begin{figure}[t]
    \centering
    \includegraphics[width=0.8\linewidth]{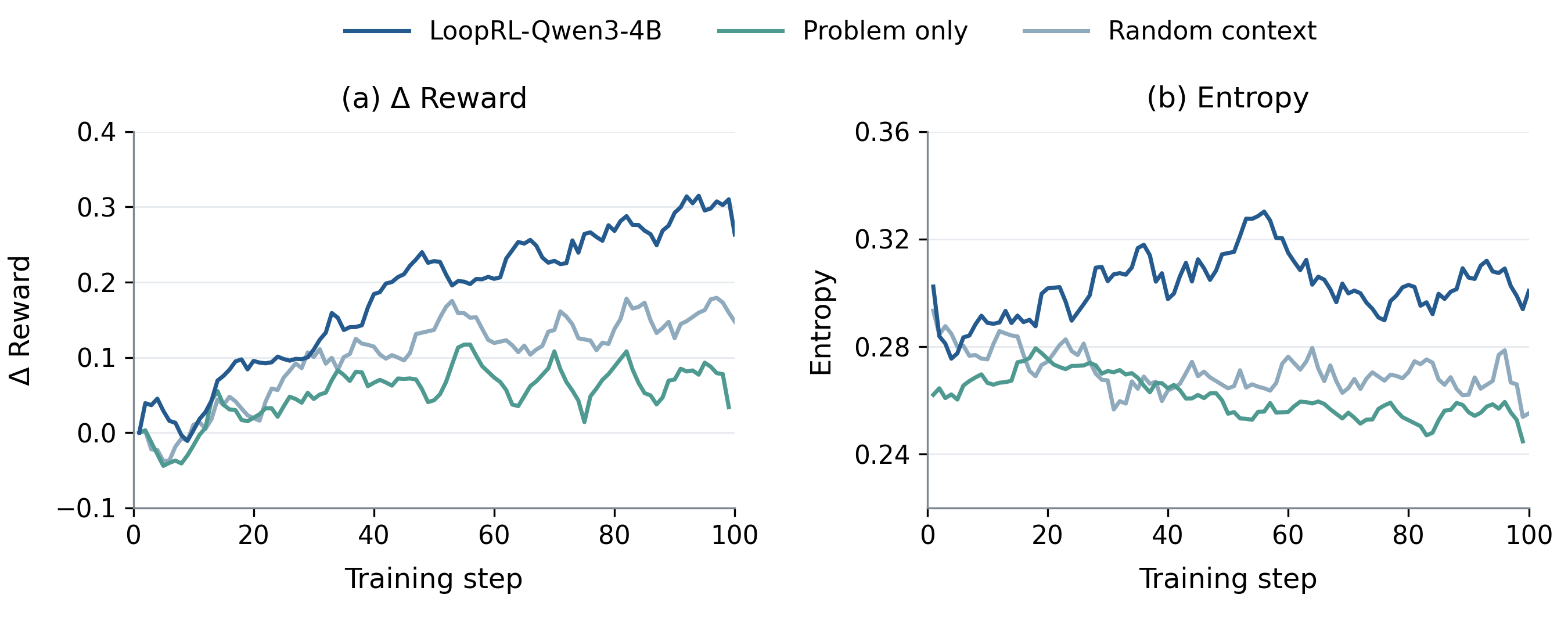}
    \caption{\textbf{Training dynamics of selected offline data, problem only prompts, and random context.} Starting from Qwen3-4B-Thinking-2507, we compare GRPO on selected contexts (\name-Qwen3-4B, dark blue), problem only prompts (problem only, teal), and random contexts (random context, blue gray), using a batch size of 64. All three setups use the same problem set, and random context augments each problem with a solution--feedback pair from a randomly chosen collection loop. Panel (a) presents $\Delta$ reward, defined as the mean reward at each step minus the initial reward. Panel (b) presents policy entropy. These  curves are smoothed by a centered five-point moving average.}
    \label{fig:selected_prefix_training}
\end{figure}

To ablate over the effect of curated dataset, we run three parallel training starting from Qwen3-4B-Thinking-2507 with exactly the same underlying problem set (Figure~\ref{fig:selected_prefix_training}).
``Problem only'' uses the problem statement alone.
``Random context'' adds a stored solution--feedback pair by randomly choosing one collection loop for each problem. \name-Qwen3-4B is trained on \(P_{\mathrm{selected}}\), with the context for each problem chosen according to the selection rule above.

The training curves show a progression from problem only to random context and then to \name.
In Figure~\ref{fig:selected_prefix_training}a, problem-only training yields modest improvements over its initial reward.
Adding a randomly chosen solution--feedback pair increases these reward gains, while selecting the pair with \name yields the largest overall gains.
This progression suggests that providing offline interaction context helps learning, and that choosing which context to provide brings a further benefit.

Figure~\ref{fig:selected_prefix_training}b shows an overall increase in policy entropy under \name-Qwen3-4B, while entropy under problem only and random context training trends downward. Higher policy entropy reflects a less concentrated distribution over next-token choices, leaving more room to sample alternative continuations during optimization. At step 100, \name-Qwen3-4B also achieves a higher mean evaluation accuracy of $81.4\%$ across HMMT Nov 2025, HMMT Feb 2026 and AIME 2026, while problem only and random context yield $78.1\%$ and $79.9\%$, respectively.

We then continue our training run until step 160. Our RL stage takes 68 hours on 24 H200 GPUs, totaling 1,632 GPU hours.
For comparison, QED-Nano reports four days of RL training on 96 H100 GPUs, totaling 9,216 GPU hours. Full training curves of \name-Qwen3-4B can be found in Appendix~\ref{app:training_dynamics}.

\subsection{Inference Performance}

\begin{figure}[t]
    \centering
    \includegraphics[width=0.7\linewidth]{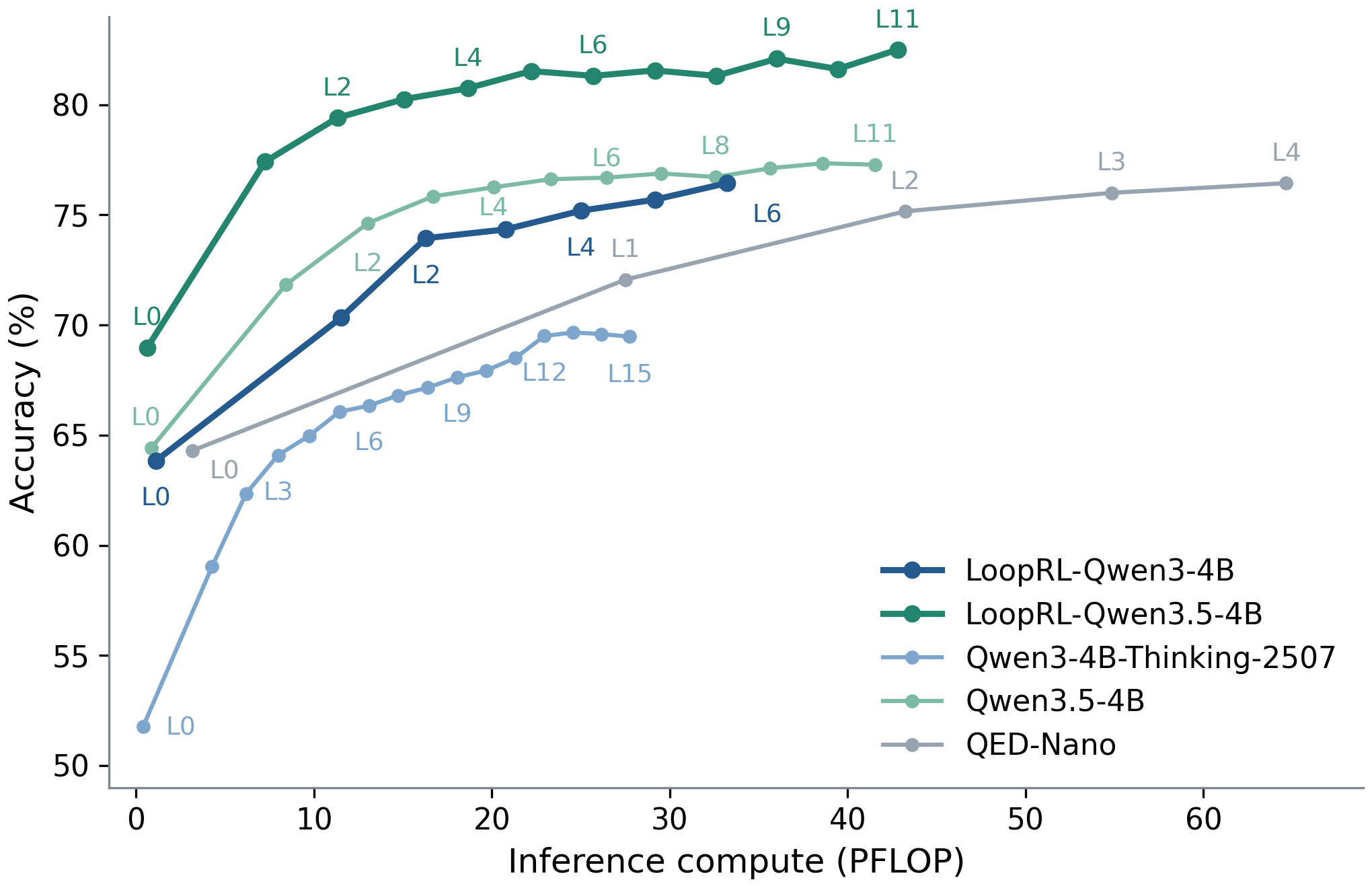}
    \caption{\textbf{Inference accuracy versus compute on IMO-AnswerBench.} Each point represents an evaluated inference loop; labels L0, L1, etc. denote loops 0, 1, and so on. \name-Qwen3-4B and \name-Qwen3.5-4B are trained from Qwen3-4B-Thinking-2507 and Qwen3.5-4B, respectively, with GRPO on the selected offline data. \name-Qwen3.5-4B achieves the highest accuracy of 82.5\% with a relatively low total computational cost of 42.8 PFLOP.}
    \label{fig:selected_prefix_compute}
\end{figure}

We evaluate our model on the IMO-AnswerBench using the multi-branch inference procedure described in Section~\ref{sec:experimental_setup}, while 
QED-Nano uses its summary-based test-time scaling configuration.
We extend inference beyond the three loops used in the controlled comparisons and plot accuracy against cumulative inference compute (Figure~\ref{fig:selected_prefix_compute}).

\paragraph{Efficient RL on Qwen3-4B-Thinking-2507.}
Both our trained model \name-Qwen3-4B and the base model improve with additional inference loops, with our model achieving higher accuracy at every inference loop.
At inference loop 3, \name-Qwen3-4B reaches $74.3\%$, compared with $64.1\%$ for the base model.
Extending inference to loop 6 raises our model's accuracy to $76.4\%$ at $33.2$ PFLOP.
QED-Nano reaches the same accuracy at $64.6$ PFLOP, so our model uses $48.6\%$ less compute.
Furthermore, these gains are achieved by applying GRPO directly to Qwen3-4B-Thinking-2507, without an additional SFT stage.

\paragraph{Transfer to Qwen3.5-4B.}
To test whether the selected data can benefit a different model, we also train Qwen3.5-4B with GRPO on the same $\mathcal{P}_{\mathrm{selected}}$.
These data were constructed from Qwen3-4B-Thinking-2507 solution attempts and Qwen3-235B-A22B-Thinking-2507 feedback, and are reused for Qwen3.5-4B training without regenerating the offline interactions.
The trained model \name-Qwen3.5-4B outperforms its base checkpoint at every inference loop while maintaining a comparable compute budget. It reaches $82.5\%$ accuracy at $42.8$ PFLOP in loop 11, compared with $77.3\%$ for the base model at the same loop.
These results show that the selected offline data remain useful for training a model different from the one that generated the solution attempts.

\section{Conclusion}
We studied how to select offline data for RL while sampling the completions used for optimization from the current policy.
Our interaction dataset makes it possible to compare training contexts.
The experiments show that answer diversity distinguishes useful failure states without needing to be maximized, that later-loop trajectories remain more effective after controlling for accuracy and diversity, and that training on a single solution--feedback pair can transfer to multi-branch inference.

To demonstrate these findings in practice, we select the latest eligible state for each problem under accuracy and diversity constraints and train models for extended test-time scaling.
The resulting Qwen3.5-4B model reaches $82.5\%$ accuracy on IMO-AnswerBench; the trained Qwen3-4B-Thinking-2507 model matches QED-Nano's accuracy with $48.6\%$ less inference compute.
Extending the analysis to other model scales and tasks, and adapting data selection as the policy changes, are directions for future work.

\subsection*{AI use statement}

In this work, we used generative AI tools for enhancing the clarity and readability of the manuscript, detecting potential typographical errors, assisting with literature retrieval and discovering of related work, generating synthetic data sets, cleaning and reformatting dataset, and implementing methods. 
We have not used generative AI tools for proposing or refining hypotheses, designing or providing feedback on research methodology or experiments, assisting with translation, supporting qualitative and thematic data analysis, and interpreting results.
Helping develop theoretical models or conceptual frameworks, formulating mathematical claims, providing critical ingredients for proving mathematical claims, and assisting in the writing of proofs are not applicable to this work.
All outputs produced by the LLMs, including manuscript text, code implementations, and synthetic data, underwent thorough human review, verification, and revision by the authors. No AI-generated content was directly adopted without careful inspection and modification. 
We take responsibility for the final content of this work, including text, claims or artifacts produced with the aid of generative AI.

\subsection*{Reproducibility Statement}
We provide the
\href{https://huggingface.co/datasets/anonymous20/LoopRL}{\name dataset}
and the
\href{https://huggingface.co/anonymous20/LoopRL-Qwen3-4B}{\name-Qwen3-4B}
and
\href{https://huggingface.co/anonymous20/LoopRL-Qwen3.5-4B}{\name-Qwen3.5-4B}
model checkpoints on Hugging Face.
Problem selection and feedback-quality evaluation are detailed in Appendices~\ref{app:offline_details} and~\ref{app:feedback_evaluator}, respectively. Appendix~\ref{app:training} specifies the training objective, rewards, and hyperparameters, while Appendix~\ref{app:evaluation} describes the evaluation procedures and inference hyperparameters. Prompt templates are provided in Appendix~\ref{app:prompts}.

\bibliography{iclr2027_conference}
\bibliographystyle{iclr2027_conference}

\appendix

\DefineVerbatimEnvironment{Prompt}{Verbatim}{
    fontsize=\footnotesize,
    breaklines=true,
    breakanywhere=true,
    breaksymbolleft={},
    breakanywheresymbolpre={},
    frame=single,
    framesep=2mm
}

\clearpage
\section{Detailed Results}

\subsection{Results on IMO-AnswerBench}

Table~\ref{tab:appendix_model_comparison} shows the comparison of our models and other leading models on IMO-AnswerBench. Our Qwen3.5-4B model trained on carefully selected contexts achieves $82.5\%$ accuracy with test-time scaling, surpassing much larger models such as DeepSeek-Math-V2 and Gemini Deep Think (IMO
Gold) and approaching the reported performance of leading closed-source models such as Gemini 3 Pro ($83.2\%$).

\begin{table}[htbp]
    \centering
    \caption{\textbf{Comparison of our models with open- and closed-source models on IMO-AnswerBench.} The upper block reports our own evaluations, while the lower block shows results reported in prior work \citep{qednano,imobench}. \name-Qwen3-4B and \name-Qwen3.5-4B are trained from Qwen3-4B-Thinking-2507 and Qwen3.5-4B, respectively, on the selected contexts $\mathcal P_{\mathrm{selected}}$. 
    Parameter counts are total billions; compute is the mean inference cost per problem in PFLOP. TTS denotes test-time scaling: our models use multi-branch aggregation (Section~\ref{sec:experimental_setup}), and QED-Nano uses its summary-based scaling~\cite{qednano}. Dashes denote unavailable values.}
    \label{tab:appendix_model_comparison}
    \begin{tabular}{@{}lccc@{}}
        \toprule
        Model & Params. (B) & Compute (PFLOP) & Accuracy (\%) \\
        \midrule
        Qwen3-4B-Thinking-2507 & 4 & 0.41 & 51.8 \\
        Qwen3.5-4B & 4 & 0.86 & 64.4 \\
        QED-Nano & 4 & 3.19 & 64.3 \\
        \textbf{\name-Qwen3-4B} & 4 & 1.14 & 63.8 \\
        \textbf{\name-Qwen3.5-4B} & 4 & 0.64 & 69.0 \\
        QED-Nano + TTS & 4 & 64.64 & 76.4 \\
        \textbf{\name-Qwen3-4B + TTS} & 4 & 33.21 & 76.4 \\
        \textbf{\name-Qwen3.5-4B + TTS} & 4 & 42.81 & 82.5 \\
        \midrule
        GPT-OSS-20B & 21 & --- & 61.5 \\
        Qwen3-30B-A3B & 30.5 & --- & 67.0 \\
        GPT-OSS-120B & 117 & --- & 70.5 \\
        Qwen3-235B-A22B & 235 & --- & 70.5 \\
        DeepSeek-Math-V2 & 685 & --- & 75.8 \\
        GPT-5 & --- & --- & 65.6 \\
        Gemini 2.5 Pro & --- & --- & 68.2 \\
        Grok 4 & --- & --- & 73.1 \\
        Gemini Deep Think (IMO Gold) & --- & --- & 80.0 \\
        Gemini 3 Pro & --- & --- & 83.2 \\
        \bottomrule
    \end{tabular}
\end{table}

\subsection{Results on HMMT and AIME}

Table~\ref{tab:appendix_benchmark_rounds} reports results of the base and RL-trained models on HMMT Nov 2025, AIME 2026, and HMMT Feb 2026 at inference loop 3; RL improves the three-benchmark average from $69.65\%$ to $81.11\%$ for Qwen3-4B-Thinking-2507 and from $81.88\%$ to $85.62\%$ for Qwen3.5-4B.

\begin{table}[htbp]
    \centering
    \caption{\textbf{Accuracy at inference loop 3 on HMMT and AIME.} All accuracies are percentages. Average is the unweighted mean over the three benchmarks.}
    \label{tab:appendix_benchmark_rounds}
    \begin{tabular}{@{}lcccc@{}}
        \toprule
        Model & HMMT25Nov & AIME26 & HMMT26Feb & Average \\
        \midrule
        Qwen3-4B-Thinking-2507 & 67.7 & 82.9 & 58.3 & 69.7 \\
        Qwen3.5-4B & 82.9 & 90.0 & 72.7 & 81.9 \\
        \textbf{\name-Qwen3-4B} & 84.6 & 87.9 & 70.8 & 81.1 \\
        \textbf{\name-Qwen3.5-4B} & 86.7 & 92.9 & 77.3 & 85.6 \\
        \bottomrule
    \end{tabular}
\end{table}

\section{Additional Experimental Results}

\subsection{Results on Apex Shortlist}
\label{app:apex}

\begin{figure}[htbp]
    \centering
    \includegraphics[width=0.6\linewidth]{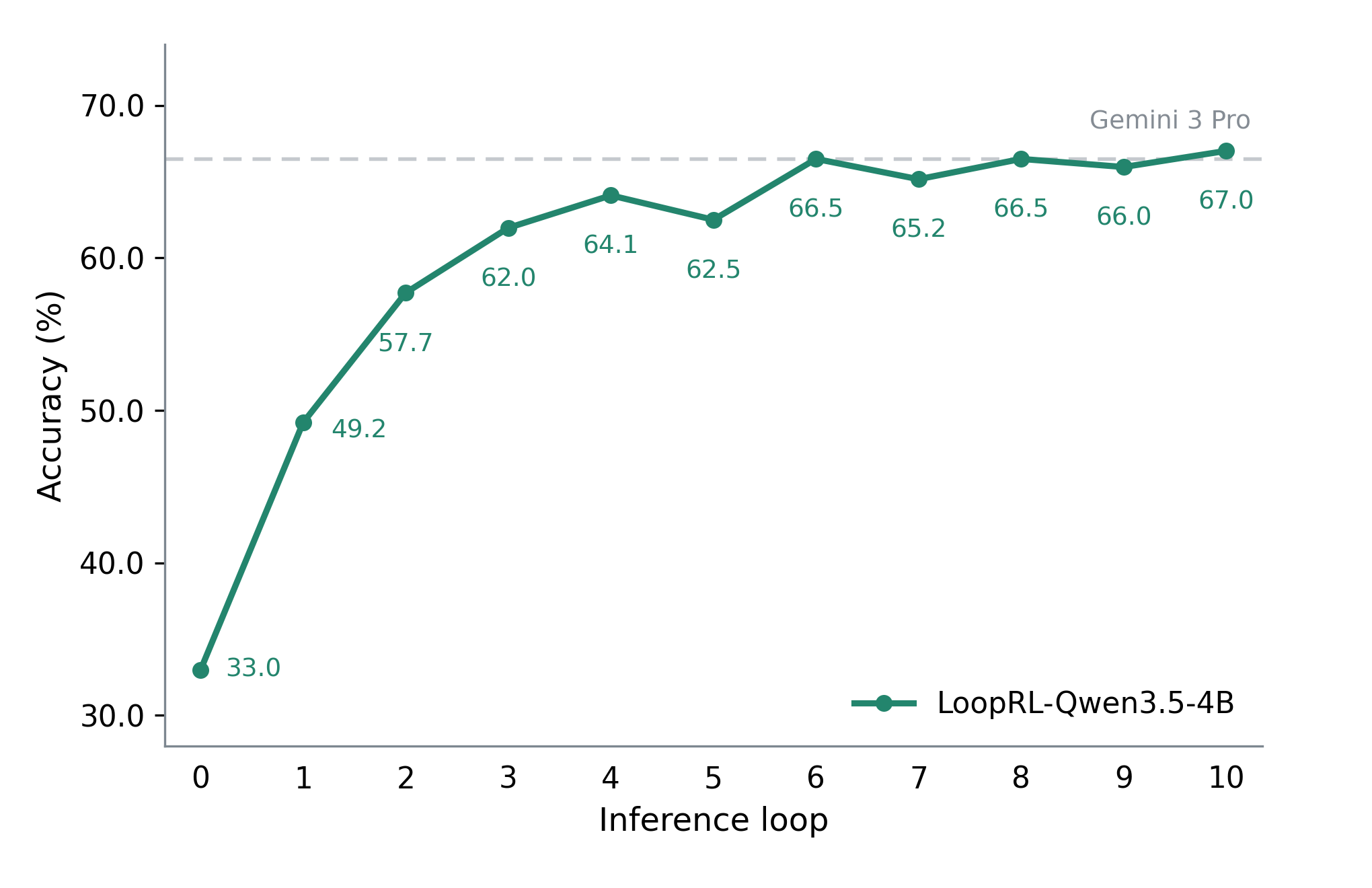}
    \caption{\textbf{Accuracy on Apex Shortlist.} \name-Qwen3.5-4B is evaluated at inference loops 0--10. The light gray dashed line marks the $66.5\%$ accuracy of Gemini 3 Pro reported by the MathArena leaderboard.}
    \label{fig:appendix_apex_shortlist}
\end{figure}

We additionally evaluate \name-Qwen3.5-4B on Apex Shortlist \citep{dekoninck2026beyond}, using the multi-branch aggregation inference similar to IMO-AnswerBench. Figure~\ref{fig:appendix_apex_shortlist} shows our model reaches $67.0\%$ accuracy, outperforming Gemini 3 Pro\footnote{\url{https://matharena.ai/?comp=apex--shortlist_2025&view=problem}} ($66.5\%$).

\subsection{Improving Pass@8 on IMO-AnswerBench}

\begin{figure}[htbp]
    \centering
    \includegraphics[width=0.5\linewidth]{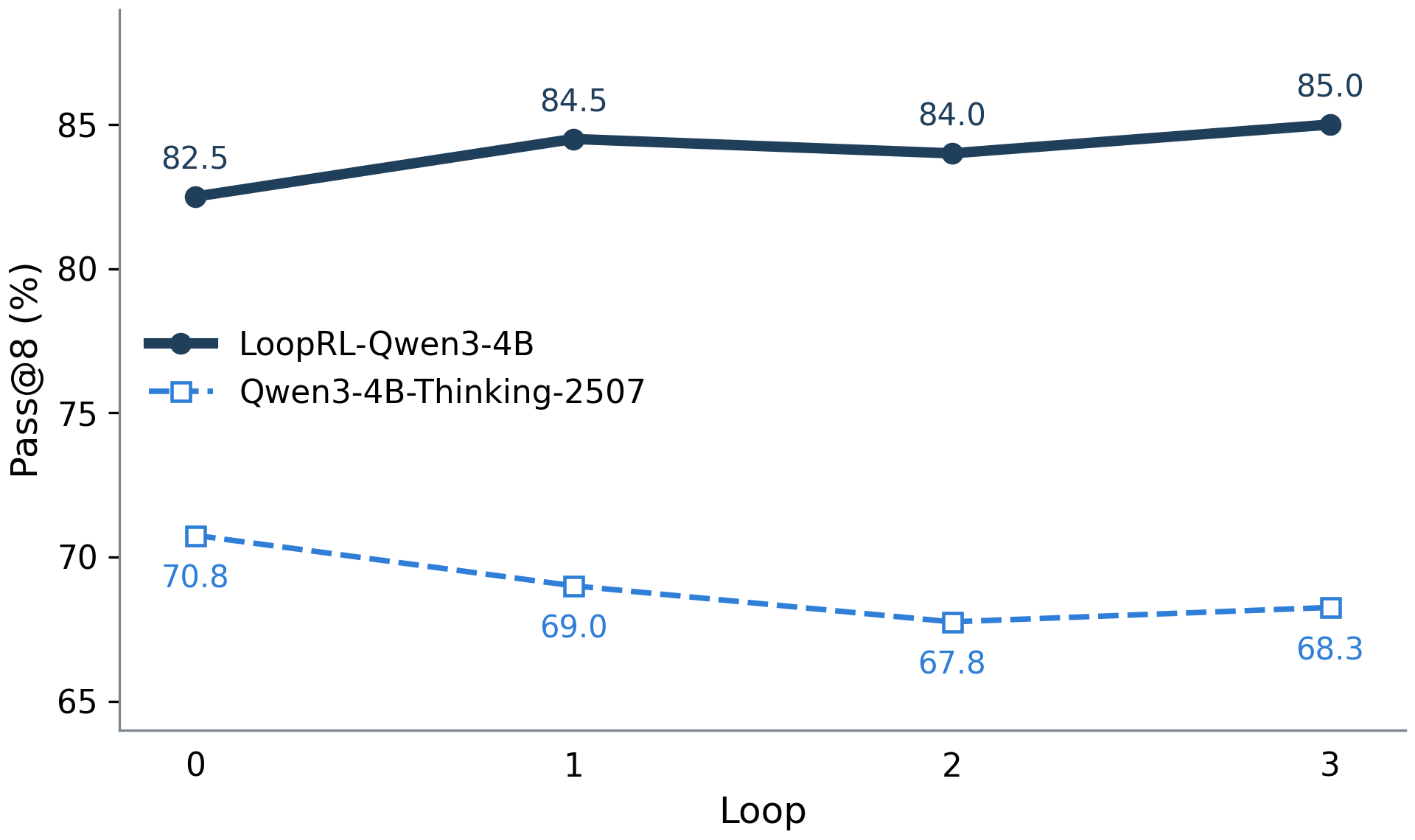}
    \caption{\textbf{Pass@8 across inference loops on IMO-AnswerBench.} \name-Qwen3-4B is trained from Qwen3-4B-Thinking-2507, with GRPO on the selected offline data. The pass@8 score is the percentage of problems with at least one correct candidate among the eight generated solutions.}
    \label{fig:selected_prefix_pass8}
\end{figure}

To assess how often the candidate set contains a correct solution, we compare our trained Qwen3-4B-Thinking-2507 model with the base model using Pass@8 (Figure~\ref{fig:selected_prefix_pass8}).
We measure this metric separately within each loop: a problem counts as solved if at least one of the eight candidates generated in that loop is correct.

Our model improves Pass@8 at every inference loop.
At loop 0, when inference starts from the problem alone, it achieves $82.5\%$, exceeding the base model's $70.8\%$ by $11.8$ percentage points.
It maintains Pass@8 between $84.0\%$ and $85.0\%$ over loops 1--3, reaching $85.0\%$ at loop 3.
The base model reaches $68.3\%$ at loop 3, leaving a gap of $16.8$ percentage points.

\subsection{Training Dynamics for \name-Qwen3-4B}
\label{app:training_dynamics}

\begin{figure}[htbp]
    \centering
    \includegraphics[width=\linewidth]{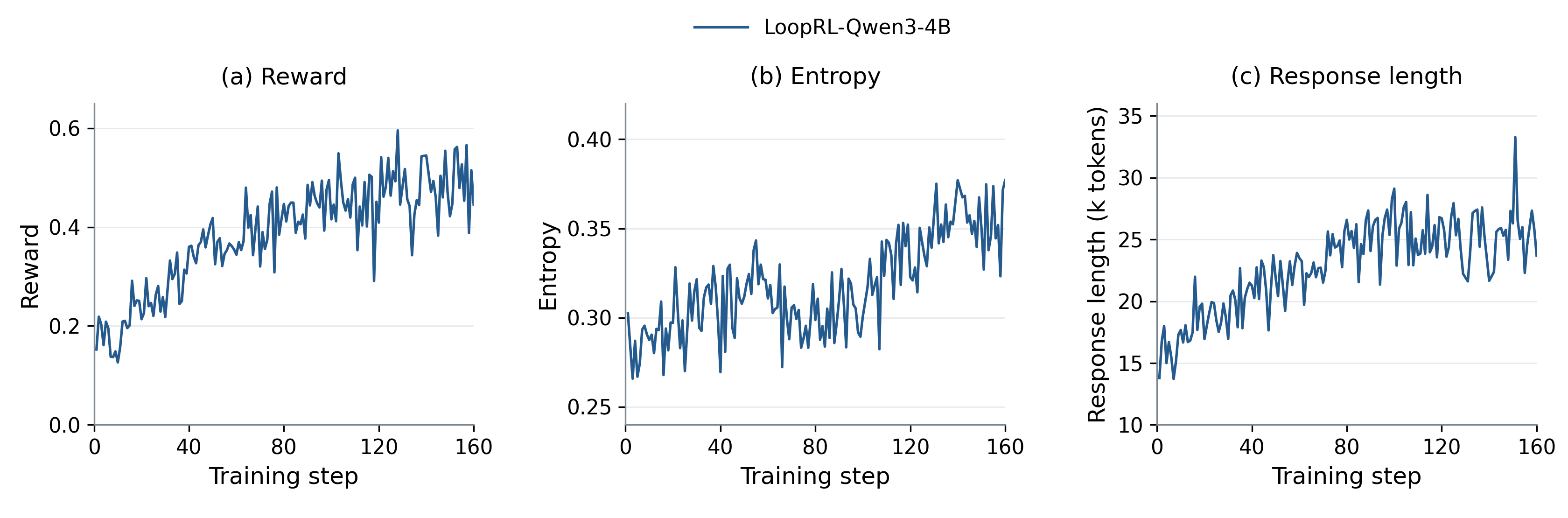}
    \caption{\textbf{Full training dynamics of \name-Qwen3-4B.} Starting from Qwen3-4B-Thinking-2507, we apply GRPO to selected contexts $\mathcal{P}_{\mathrm{selected}}$. Panels show (a) mean rollout reward, (b) mean policy entropy, and (c) mean response length in thousands of tokens.}
    \label{fig:appendix_looprl_training}
\end{figure}

Figure~\ref{fig:appendix_looprl_training} presents the full logged training trajectory of \name-Qwen3-4B, extending the first 100 steps shown in Figure~\ref{fig:selected_prefix_training} through step 160.
Reward increases over training, and policy entropy is higher toward the end of the run. Response length grows early in training and then fluctuates at a higher level.

\subsection{Training Dynamics for \name-Qwen3.5-4B}
\label{app:qwen35_training_dynamics}

\begin{figure}[htbp]
    \centering
    \includegraphics[width=\linewidth]{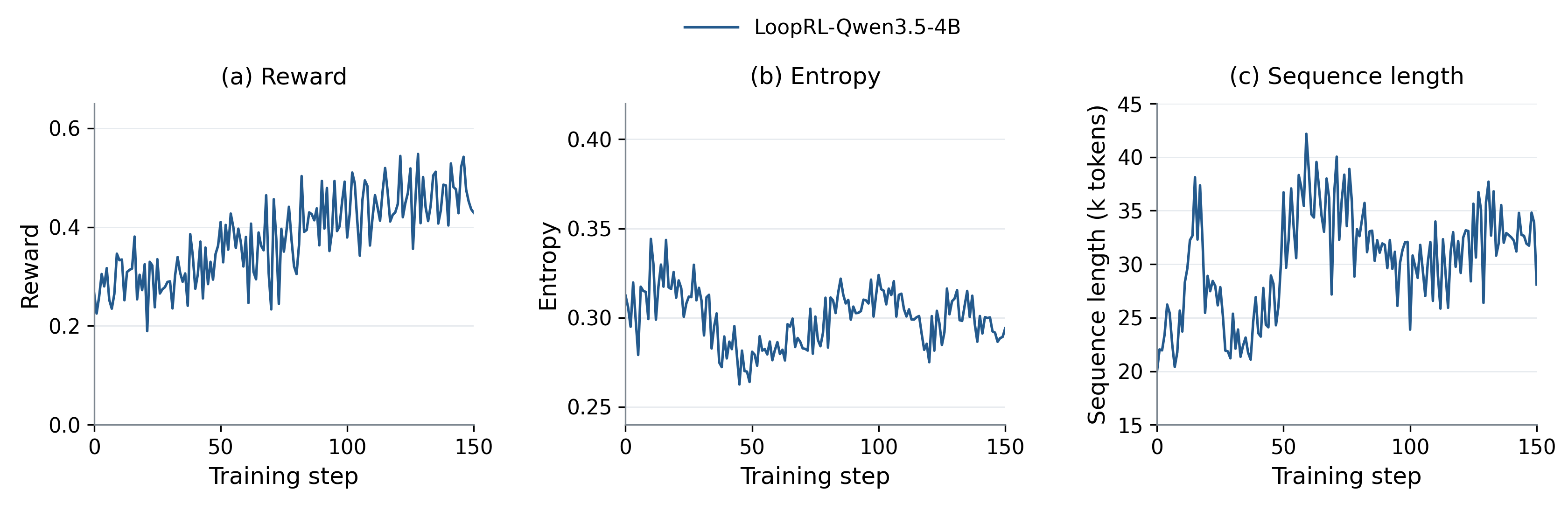}
    \caption{\textbf{Training dynamics of \name-Qwen3.5-4B.} Starting from Qwen3.5-4B, we apply GRPO to the selected contexts $\mathcal{P}_{\mathrm{selected}}$. Panels show (a) mean rollout reward, (b) mean policy entropy, and (c) mean actor sequence length in thousands of tokens.}
    \label{fig:appendix_looprl_qwen35_training}
\end{figure}

Figure~\ref{fig:appendix_looprl_qwen35_training} presents the full logged training trajectory of \name-Qwen3.5-4B, using GRPO on the same selected offline contexts as \name-Qwen3-4B.

\subsection{Training Dynamics for All-Incorrect Contexts}

We further examine the comparison between diversities of 1 and 2 among all-incorrect contexts through the training dynamics of Qwen3-4B-Thinking-2507.

\begin{figure}[htbp]
    \centering
    \includegraphics[width=0.8\linewidth]{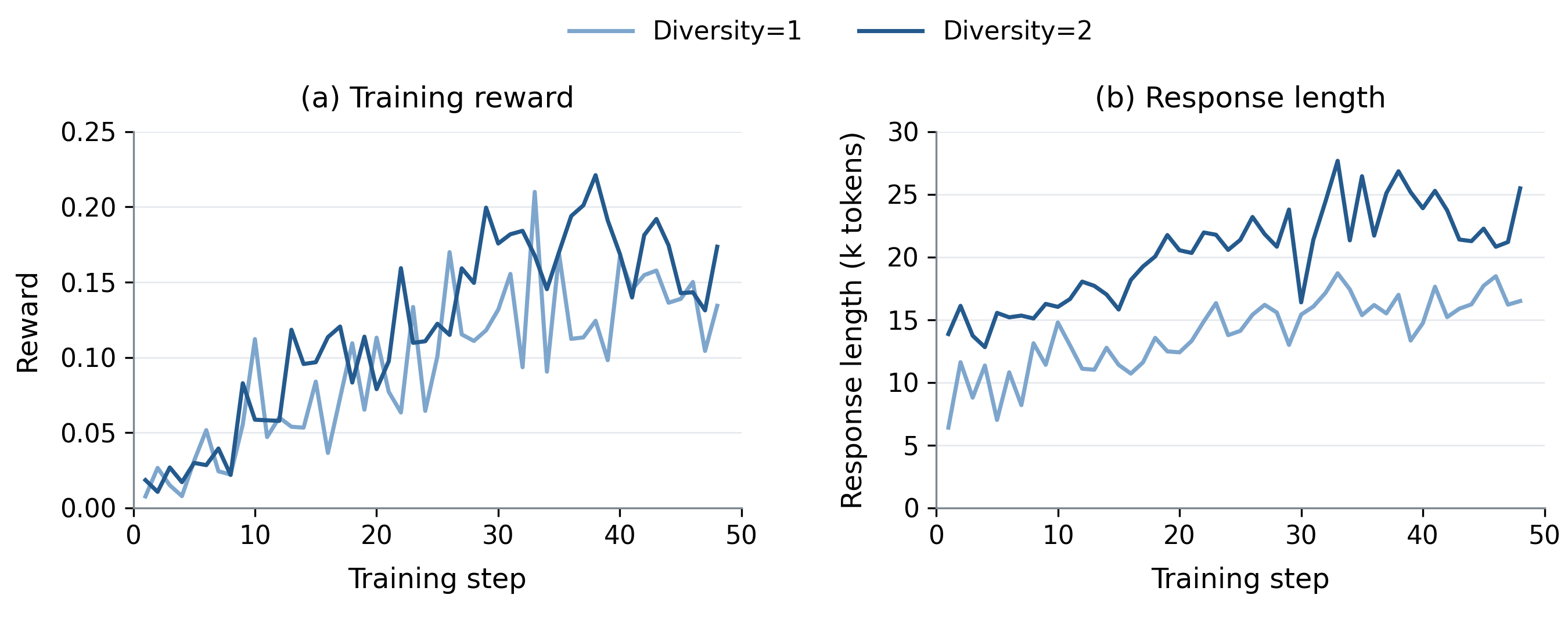}
    \caption{\textbf{Training dynamics on all-incorrect offline contexts.} Qwen3-4B-Thinking-2507 is trained on the two zero-accuracy subsets with mean answer diversities of 1 and 2 measured from eight offline continuations per context. (a) Mean training reward. (b) Mean response length in thousands of tokens. Curves show the unsmoothed values at training steps 1--48.}
    \label{fig:appendix_all_incorrect_training}
\end{figure}

Both runs show substantial reward improvements in Figure~\ref{fig:appendix_all_incorrect_training}. These results show that all-incorrect contexts can still provide learning signals during GRPO training, and contexts with $D=2$ provide stronger signals than $D=1$. Discarding zero-accuracy context would therefore remove potentially useful training data.

\subsection{Loop Count Comparison with Accuracy Control Only}

Besides the studies in Section~\ref{sec:loop_ablation}, we additionally compare training contexts from \textsc{Loop-0} through \textsc{Loop-4} while matching their offline accuracy distributions and leaving answer diversity uncontrolled. 

Table~\ref{tab:appendix_accuracy_only_loop} shows that accuracy does not increase monotonically with training loop count under this accuracy-only control. This comparison motivates controlling both accuracy and diversity when assessing the value of later-loop contexts.

\begin{table}[htbp]
    \centering
    \caption{\textbf{Loop count comparison with accuracy control only.} Rows indicate training context, following Section~\ref{sec:training_contexts}. The second and third columns report mean offline accuracy $A$ (in percent) and mean answer diversity $D$. The final three columns report accuracy (\%) on HMMT Nov 2025, AIME 2026, and HMMT Feb 2026 at inference loop 3. Each subset contains 2,730 contexts; offline accuracy distributions are approximately matched, while diversity is not controlled.}
    \label{tab:appendix_accuracy_only_loop}
    \begin{tabular}{@{}lccccc@{}}
        \toprule
        Training context & Mean $A$ (\%) & Mean $D$ & HMMT25Nov & AIME26 & HMMT26Feb \\
        \midrule
        \textsc{Loop-0} & 26.22 & 3.32 & 68.1 & 78.8 & 56.1 \\
        \textsc{Loop-1} & 26.42 & 2.55 & 74.8 & 78.3 & 60.6 \\
        \textsc{Loop-2} & 26.20 & 2.29 & 75.4 & 80.8 & 60.6 \\
        \textsc{Loop-3} & 26.34 & 2.11 & 79.2 & 83.8 & 64.4 \\
        \textsc{Loop-4} & 26.19 & 2.05 & 73.1 & 79.6 & 59.5 \\
        \bottomrule
    \end{tabular}
\end{table}

\subsection{Prompt NLL and Length Across Loops}
\label{app:prompt_nll}

\begin{table}[htbp]
    \centering
    \caption{\textbf{Prompt NLL and length across loops.} We report the mean NLL and the mean prompt length for each loop.}
    \label{tab:appendix_prompt_nll}
    \begin{tabular}{@{}lcc@{}}
        \toprule
        Loop & Mean prompt NLL & Mean prompt length \\
        \midrule
        \textsc{Loop-1} & 1.1473 & 1565.5 \\
        \textsc{Loop-2} & 1.0463 & 1837.5 \\
        \textsc{Loop-3} & 0.9892 & 1787.9 \\
        \textsc{Loop-4} & 0.9855 & 1808.5 \\
        \bottomrule
    \end{tabular}
\end{table}

We compute the mean negative log-likelihood (NLL) of prompts from loops 1--4 and compare it with mean prompt length.
Table~\ref{tab:appendix_prompt_nll} shows that mean prompt NLL decreases monotonically from \textsc{Loop-1} to \textsc{Loop-4}, whereas mean prompt length is not monotonic.
This pattern may provide a clue to why contexts drawn from different loops lead to different RL outcomes (Section~\ref{sec:loop_ablation}).
We leave a detailed investigation of the underlying mechanism and any causal relationship between prompt NLL and RL performance to future work.

\subsection{Solution-only training for \name-Qwen3-4B}
\label{app:solution_only}

\begin{figure}[htbp]
    \centering
    \includegraphics[width=\linewidth]{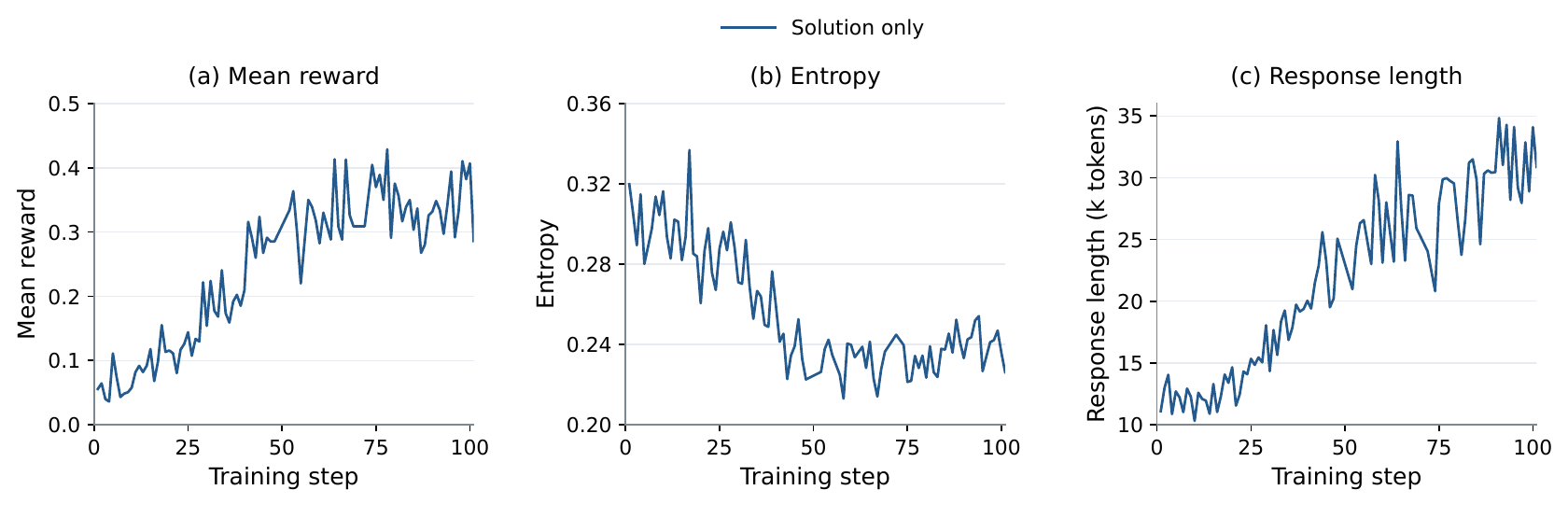}
    \caption{\textbf{Solution-only training dynamics for Qwen3-4B.} The panels show (a) mean rollout reward, (b) mean policy entropy, and (c) mean response length in thousands of tokens. }
    \label{fig:solution_only_dynamics}
\end{figure}

We train the solution-only variant on the selected contexts of \name, including problems and stored solutions, omitting the accompanying feedback. Figure~\ref{fig:solution_only_dynamics} shows its training dynamics. 

In sequential refinement, the solution-only variant revises its preceding solution, while standard \name also receives its own feedback on that solution. In multi-branch aggregation, the solution-only variant aggregates three of its preceding solution without any feedback. With sequential refinement at loop~3, the solution-only variant scores higher on both HMMT contests, while standard \name scores higher on AIME 2026. With aggregation on IMO-AnswerBench at loop~2, standard \name scores $73.94\%$ and solution-only scores $72.43\%$. Mean accuracy across these four benchmarks is $79.33\%$ for solution-only and $79.32\%$ for standard \name. Prompt templates are provided in Figure~\ref{app:hmmtaimo_initial_prompt}--~\ref{app:imo_merger}.

\begin{table}[htbp]
    \centering
    \caption{\textbf{Candidate accuracy (\%) with and without feedback.} Sequential refinement uses inference loop~3 and aggregation uses inference loop~2. Avg. is the unweighted mean of the four benchmark accuracies at the indicated loops.}
    \label{tab:solution_only_loop3}
    \small
    \begin{tabular}{@{}lccccc@{}}
        \toprule
        & \multicolumn{3}{c}{Sequential refinement } & Aggregation & \\
        \cmidrule(lr){2-4}\cmidrule(lr){5-5}
        Qwen3-4B configuration & HMMTNov25 & HMMTFeb26 & AIME26 & IMO-AnswerBench & Avg. \\
        \midrule
        \name (with feedback) & 84.58 & 70.83 & \textbf{87.92} & \textbf{73.94} & 79.32 \\
        Solution-only & \textbf{86.67} & \textbf{71.97} & 86.25 & 72.43 & \textbf{79.33} \\
        \bottomrule
    \end{tabular}
\end{table}

\subsection{Comparing QED-Nano and \name under a Common Scaffold}
\label{app:common_scaffold}

We evaluate QED-Nano on IMO-AnswerBench using our solution--feedback aggregation scaffold and compare it with \name-Qwen3-4B and \name-Qwen3.5-4B under the same scaffold. Table~\ref{tab:common_scaffold} reports QED-Nano at inference loops 0--4. Compute follows the accounting used in Figure \ref{fig:selected_prefix_compute}.

\begin{table}[htbp]
    \centering
    \caption{\textbf{Accuracy and compute under our feedback scaffold on IMO-AnswerBench.} QED-Nano is reported at loops 0--4. Effective PFLOPs follow the accounting described above.}
    \label{tab:common_scaffold}
    \small
    \begin{tabular}{@{}lrrr@{}}
        \toprule
        Model & Inference loop & Accuracy (\%) & Compute (PFLOPs) \\
        \midrule
        QED-Nano (our scaffold) & 0 & 63.88 & 2.12 \\
         & 1 & 71.49 & 22.03 \\
         & 2 & 74.16 & 36.25 \\
         & 3 & 74.69 & 47.80 \\
         & 4 & 76.19 & 57.85 \\
        \midrule
        \name-Qwen3-4B & 6 & 76.44 & \textbf{33.21} \\
        \name-Qwen3.5-4B & 11 & \textbf{82.50} & 42.81 \\
        \bottomrule
    \end{tabular}
\end{table}

Compared with QED-Nano at loop 4, \name-Qwen3-4B at loop 6 achieves $0.25$ percentage points higher accuracy with $42.6\%$ less compute. \name-Qwen3.5-4B at loop 11 improves accuracy by $6.31$ percentage points with $26.0\%$ less compute. The accuracy and compute advantages therefore persist when all three models use our feedback scaffold.

\section{Inference Compute Estimation}

We estimate the principal arithmetic operations for text generation from the model architecture. Architecture dimensions follow the official Qwen3-4B and Qwen3.5-4B configurations.

Consider a generation call with $I\geq1$ input tokens and $O\geq1$ output tokens. Prefill processes $I$ positions and produces the first output; the following $O-1$ decode steps each process one position. The backbone therefore processes $S=I+O-1$ positions. We assume an empty cache at the start of each call and reuse the KV cache or recurrent state within that call. No prefix-cache sharing is credited across candidates or requests. Both model families have the form to compute FLOPs:
\begin{equation}
    \widehat F(I,O)=AS+BS(S+1)+CO,
    \qquad S=I+O-1.
    \label{eq:appendix_flops}
\end{equation}
The three terms count fixed backbone work per processed position (linear term), causal full-attention work (quadratic term), and output-vocabulary projections. Table~\ref{tab:appendix_compute_coefficients} shows model configurations and the coefficients $A$, $B$ and $C$. Separate calls are estimated separately and then summed.

\begin{table}[htbp]
    \centering
    \caption{Architecture dimensions and FLOPs coefficients for inference. $A,B$ and $C$ are three coefficients for computing FLOPs.}
    \label{tab:appendix_compute_coefficients}
    \begin{tabular}{lrr}
        \toprule
        Quantity & Qwen3-4B & Qwen3.5-4B \\
        \midrule
        Hidden size $d$ & 2,560 & 2,560 \\
        MLP intermediate size $m$ & 9,728 & 9,216 \\
        Total text layers $L$ & 36 & 32 \\
        Full-attention layers $L_f$ & 36 & 8 \\
        Gated DeltaNet layers $L_\Delta$ & 0 & 24 \\
        Full-attention query heads $h_q$ / KV heads $h_{\mathrm{kv}}$ & 32 / 8 & 16 / 4 \\
        Full-attention head dimension $d_h$ & 128 & 256 \\
        Query width $Q$ / KV width $K$ & 4,096 / 1,024 & 4,096 / 1,024 \\
        Vocabulary size $V$ & 151,936 & 248,320 \\
        \midrule
        $A$: fixed backbone FLOPs per position & 7,266,631,680 & 7,228,030,976 \\
        $B$: causal-attention coefficient & 294,912 & 65,536 \\
        $C$: output-head FLOPs per output token & 777,912,320 & 1,271,398,400 \\
        \bottomrule
    \end{tabular}
\end{table}

\subsection{Full Attention, MLPs, and the Output Head}

Let $Q=h_qd_h$ and $K=h_{\mathrm{kv}}d_h$ be the query and key/value projection widths. The three SwiGLU matrices cost $6dm$ FLOPs per layer and position. Query, key, value, and output projections cost $4d(Q+K)$ FLOPs in a full-attention layer; Qwen3.5 additionally uses an output-gate projection costing $2dQ$.

When a position attends to $n$ tokens, the query--key and attention--value products together cost $4Qn$ FLOPs per layer. Counting causally valid pairs gives
\begin{equation}
    \frac{I(I+1)}{2}+\sum_{j=1}^{O-1}(I+j)
    =\frac{S(S+1)}{2}.
\end{equation}
Consequently $B=2L_fQ$. The output projection costs $C=2dV$ FLOPs per generated token.
For Qwen3-4B, all $L$ layers use full attention, giving
\begin{equation}
\begin{split}
    A_{\mathrm{Qwen3}}&=L\left[6dm+4d(Q+K)\right]\\
                     &=7{,}266{,}631{,}680. 
\end{split}
\end{equation}
Here $B=2L_fQ=294{,}912$ and $C=2dV=777{,}912{,}320$. This calculation applies to our trained Qwen3-4B-Thinking-2507 model and the Qwen3-4B-based QED-Nano comparison.

\subsection{Gated DeltaNet Accounting for Qwen3.5-4B}

Qwen3.5-4B has $L_f$ full-attention layers and $L_\Delta=L-L_f$ Gated DeltaNet layers. Let $h_k^\Delta=16$ and $h_v^\Delta=32$ denote the key- and value-head counts of each DeltaNet layer, with $d_k=d_v=128$. Queries and keys are expanded to $h_v^\Delta$ value heads for the recurrence. Each head maintains a $d_k\times d_v$ matrix state. With decay and update gates $\alpha_t$ and $\beta_t$, the core operations are
\begin{align}
    \bar H_t&=\alpha_tH_{t-1}, &
    p_t&=k_t^\top\bar H_t, &
    \delta_t&=\beta_t(v_t-p_t),\\
    H_t&=\bar H_t+k_t\delta_t^\top, &
    y_t&=q_t^\top H_t.
\end{align}
They denote state decay, prediction, residual gating, state update, and readout cost, respectively, and cost
\begin{equation}
    d_kd_v+2d_kd_v+2d_v+2d_kd_v+2d_kd_v
    =7d_kd_v+2d_v
\end{equation}
FLOPs per head and position. The recurrence thus costs
\begin{equation}
    F_{\Delta,\mathrm{rec}}
    =h_v^\Delta(7d_kd_v+2d_v)
    =3{,}678{,}208
\end{equation}
FLOPs per layer and position.

The key/query projection width before head expansion is $K_\Delta=h_k^\Delta d_k=2{,}048$ and the value width is $V_\Delta=h_v^\Delta d_v=4{,}096$. Counting the projections gives
\begin{equation}
    F_{\Delta,\mathrm{proj}}
    =2d\left(2K_\Delta+3V_\Delta+2h_v^\Delta\right)
    =84{,}213{,}760
\end{equation}
FLOPs. Let $k_c=4$ denote the depthwise-convolution kernel size. Convolution over the $2K_\Delta+V_\Delta$ query/key/value channels contributes
\begin{equation}
    F_{\Delta,\mathrm{conv}}
    =2k_c(2K_\Delta+V_\Delta)
    =65{,}536
\end{equation}
FLOPs. The total non-MLP cost per layer and position is
\begin{equation}
    F_\Delta
    =F_{\Delta,\mathrm{proj}}+F_{\Delta,\mathrm{conv}}+F_{\Delta,\mathrm{rec}}
    =87{,}957{,}504.
\end{equation}
Including all MLPs and the additional full-attention gates,
\begin{equation}
\begin{split}
    A_{\mathrm{Qwen3.5}}
    ={}&6Ldm+L_f\left[4d(Q+K)+2dQ\right]+L_\Delta F_\Delta\\
    ={}&7{,}228{,}030{,}976.
\end{split}
\end{equation}
Here $B=2L_fQ=65{,}536$ and $C=2dV=1{,}271{,}398{,}400$.

\section{Implementation Details}
\label{app:implementation}

\subsection{Problem selection for building loop dataset}
\label{app:offline_details}

We construct the loop dataset from Nemotron-Math-v2 \citep{nemotronmathv2}. We retain problems with simple final-answer formats for which Math-Verify\footnote{\url{https://github.com/huggingface/Math-Verify}} is able to judge the correctness of a generated answer against the reference answer. For example, a numerical answer of $0.5$ can be verified as equivalent to a reference answer of $1/2$. This allows us to use Math-Verify for automatic reward computation during RL. This procedure retains approximately 6,000 problems. Moreover, after building the multi-loop dataset, eight offline continuations are generated conditioned on \textsc{Loop-4} contexts, to provide statistics $A$ and $D$ for \textsc{Loop-4} contexts.

\subsection{Feedback-quality evaluator}
\label{app:feedback_evaluator}
We use GPT-5 to evaluate the feedback. This evaluator receives the reference answer along with the problem, solution, and feedback. It gives a score that assesses how specifically and constructively the feedback addresses the solution's reasoning. The score supplies the feedback-quality value in Equation~\ref{eq:feedback_selection}. Figure~\ref{app:quality_prompt} gives the rubric.

\subsection{Training Objective and Rewards}
\label{app:training}

\paragraph{RL training.}
We employ the GRPO algorithm \citep{grpo} and eliminate the KL divergence term. Let $x$ be a fixed training context, and sample $G$ fresh responses $y_i\sim\pi_{\mathrm{old}}(\cdot\mid x)$ from the rollout policy. The stored solutions and feedback are part of $x$ and are excluded from the policy loss. The clipped GRPO surrogate uses the token probability ratio
\begin{equation}
    \rho_{i,j}(\theta)=
    \frac{\pi_\theta(y_{i,j}\mid x,y_{i,<j})}
         {\pi_{\mathrm{old}}(y_{i,j}\mid x,y_{i,<j})}.
\end{equation}
The training objective is
\begin{equation}
\begin{gathered}
    \ell_{i,j}(\theta)=\min\left\{\rho_{i,j}(\theta)\widehat a_i,\,
    \operatorname{clip}\!\left(\rho_{i,j}(\theta),1-\epsilon,1+\epsilon\right)\widehat a_i\right\},\\
    J_{\mathrm{clip}}(\theta)
    =\mathbb E_{x,\{y_i\}_{i=1}^{G}}\left[
    \frac{1}{G}\sum_{i=1}^{G}\frac{1}{|y_i|}
    \sum_{j=1}^{|y_i|}\ell_{i,j}(\theta)\right].
\end{gathered}
\label{eq:appendix_grpo}
\end{equation}
Here $\widehat a_i$ is the outcome advantage shared by response tokens:
\begin{equation}
    \widehat a_i=\frac{R_i-\operatorname{mean}(\{R_i:i\in [G]\})}{\operatorname{std}(\{R_i:i\in [G]\})+\delta},
    \label{eq:appendix_advantage}
\end{equation}
where $\delta$ is a numerical stabilizer. 

\paragraph{Task reward, truncation, and answer format.}
\label{app:reward}
Generated answers are judged with Math-Verify. Correct and incorrect answers receive task rewards of 1 and 0. For a rollout that hits the generation limit, we remove its final 3,000 tokens, append the instruction in Figure~\ref{app:force_prompt}, and generate at most 3,000 new tokens to obtain an answer for reward evaluation. This forced continuation is excluded from the policy loss, and the original rollout receives a truncation penalty of 0.1. 

For a response that ends without truncation, we apply a format penalty of 0.1 if it lacks \texttt{</think>}, because evaluation consumes the answer text after this delimiter. Let $T_i$ indicate truncation, let $F_i$ indicate that an untruncated response contains the delimiter, and let $\widetilde y_i$ be the text used for verification, including a forced answer when needed. The reward is
\begin{equation}
    R_i=\mathcal V(q,\widetilde y_i)
        -0.1T_i-0.1(1-T_i)(1-F_i),
    \label{eq:appendix_reward}
\end{equation}
where $\mathcal V$ is the verifier. The format penalty applies only to untruncated responses; the two penalties are not added for the same truncated rollout. 

\paragraph{Training hyperparameters.}
Table~\ref{tab:appendix_training_hyperparameters} shows the hyperparameters for training Qwen3-4B-Thinking-2507 (used in Section~\ref{sec:data_study} and Section~\ref{sec:scaling}) and Qwen3.5-4B (used in Section~\ref{sec:scaling}). 

\begin{table}[htbp]
    \centering
    \caption{Training hyperparameters for Qwen3-4B-Thinking-2507 and Qwen3.5-4B.}
    \label{tab:appendix_training_hyperparameters}
    \begin{tabular}{lccc}
        \toprule
        Setting & Qwen3-4B-Thinking-2507 & Qwen3.5-4B \\
        \midrule
        Optimization method & GRPO & GRPO \\
        Learning rate & $3\times10^{-6}$ & $1\times10^{-6}$ \\
        Rollout temperature & 1.0 & 0.8 \\
        Top-$p$ & 1.0 & 1.0 \\
        Maximum response length (Section~\ref{sec:data_study}) & 40,000 tokens & --- \\
        Maximum response length (Section~\ref{sec:scaling}) & 56,000 tokens & 56,000 tokens\\
        Group size, $G$ (Section~\ref{sec:data_study}) & 8 & --- \\
        Group size, $G$ (Section~\ref{sec:scaling}) & 16 & 16 \\
        Batch size (Section~\ref{sec:data_study}) & 128 & --- \\
        Batch size (Section~\ref{sec:scaling}) & 64 & 64 \\
        \bottomrule
    \end{tabular}
\end{table}

\subsection{Evaluation Procedure and Hyperparameters}
\label{app:evaluation}

At inference loop 0, the model solves each benchmark problem from the problem alone (Figure~\ref{app:problem_prompt}). Sequential refinement on the HMMT/AIME benchmarks conditions each new solution on the original problem and the immediately preceding solution--feedback pair (Figure~\ref{app:revision_prompt}). The multi-branch aggregation scaffold on IMO-AnswerBench maintains eight candidates per problem: each new candidate receives three distinct pairs from the preceding pool (Figure~\ref{app:aggregation_prompt}), with the subset sampled independently for each new input. The evaluated model generates both solutions and feedback (Figure~\ref{app:feedback_prompt}).

\begin{table}[htbp]
    \centering
    \caption{Inference hyperparameters for the controlled studies (Section~\ref{sec:data_study}) and extended scaling (Section~\ref{sec:scaling}). Controlled studies use only Qwen3-4B. In both settings, values before and after the slash correspond to HMMT/AIME and IMO-AnswerBench, respectively.}
    \label{tab:appendix_evaluation_hyperparameters}
    \vspace{\baselineskip}
    \begin{tabular}{@{}lccc@{}}
        \toprule
        & Controlled studies & \multicolumn{2}{c}{Extended scaling} \\
        \cmidrule(lr){3-4}
        Setting & Qwen3-4B & \name-Qwen3-4B & \name-Qwen3.5-4B \\
        \midrule
        Solution token budget & 60,000 / 100,000 & 80,000 / 100,000 & 80,000 / 100,000 \\
        Feedback token budget & 40,000 / 80,000 & 60,000 / 80,000 & 60,000 / 80,000 \\
        Temperature & 1.0 & 1.0 & 0.8 \\
        Top-$p$ & 1.0 & 1.0 & 1.0 \\
        \bottomrule
    \end{tabular}
\end{table}

\paragraph{Final-answer verification.}
At evaluation, we use DeepSeek-V4-Flash-0731 as a final-answer judge, motivated by the complex reference answers in IMO-AnswerBench and HMMT Feb 2026. The judge receives the problem, generated answer, and reference answer. It checks final-answer equivalence, allowing algebraic, numerical, and unordered-set equivalence, and gives no partial credit. An absent or ambiguous final answer is graded incorrect. Figure~\ref{app:judge_prompt} gives the rubric.

\subsection{Data Selection for the Diversity Ablation Study}
\label{app:acc_for_div}

\begin{figure}[htbp]
    \centering
    \includegraphics[width=0.6\linewidth]{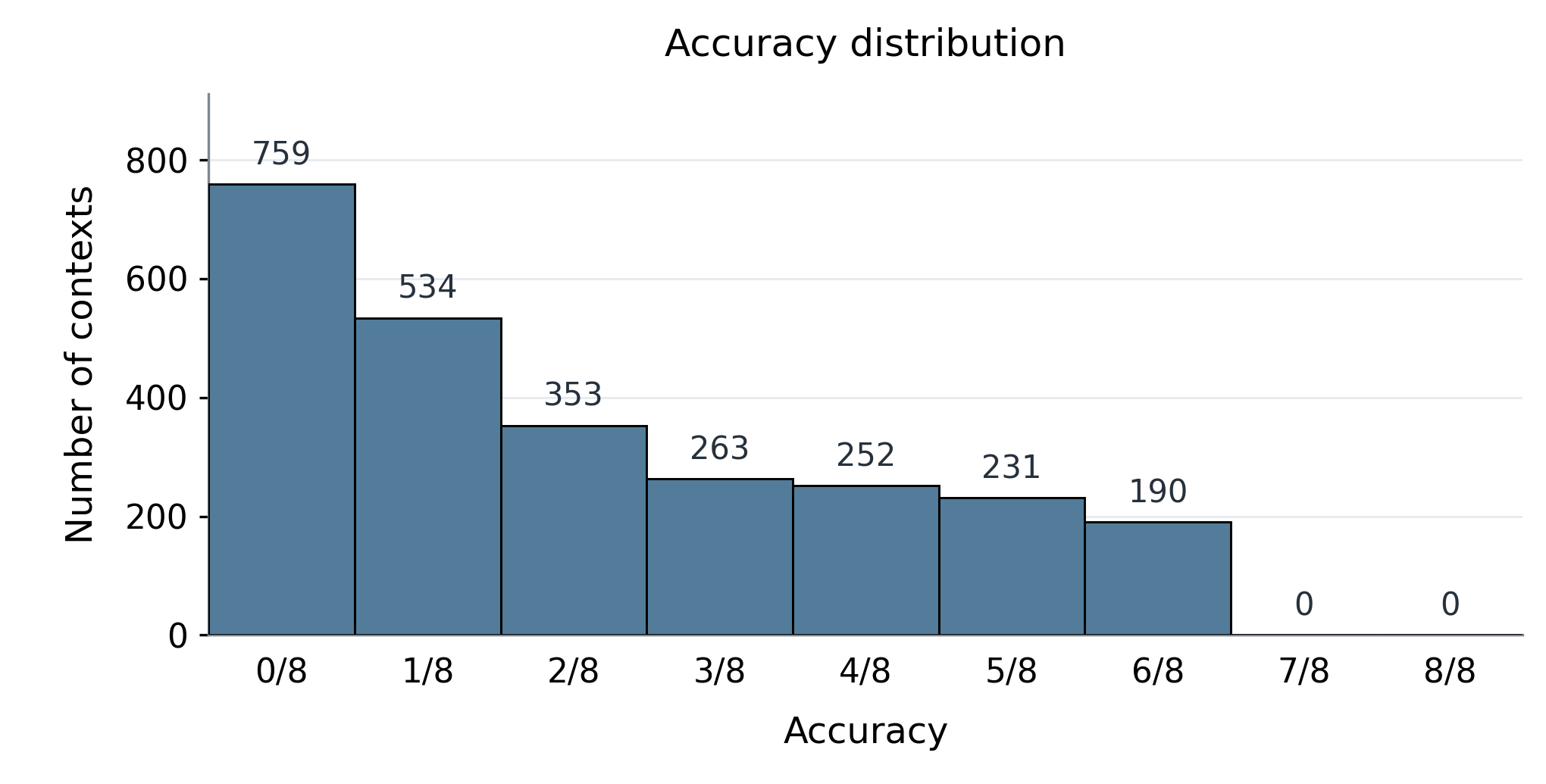}
    \caption{\textbf{Accuracy distribution for the diversity ablation.} The four subsets share this distribution, each containing 2,582 contexts.}
    \label{fig:appendix_diversity_accuracy}
\end{figure}

For the matched-accuracy diversity experiment in Figure~\ref{fig:diversity_loop_depth}a, we use \textsc{Loop-1} contexts throughout. Each of its four subsets contains 2,582 contexts and has the accuracy distribution in Figure~\ref{fig:appendix_diversity_accuracy}.

We construct the four subsets with mean diversity $1.7, 2.0, 2.8$ and $3.7$ as follows, subject to the shared accuracy distribution:

\begin{itemize}[leftmargin=*]
    \item $\overline D=1.7$: Select contexts from the $D=1$ and $D=2$ pools.
    \item $\overline D=2.0$: Select contexts exclusively from the $D=2$ pool.
    \item $\overline D=2.8$: Select contexts from the $D=2$ and $D>2$ pools.
    \item $\overline D=3.7$: Select contexts exclusively from the $D>2$ pool.
\end{itemize}

\subsection{Accuracy and Diversity Controls for the Loop Count Ablation Study}
\label{app:distributions}

\begin{figure}[htbp]
    \centering
    \includegraphics[width=0.8\linewidth]{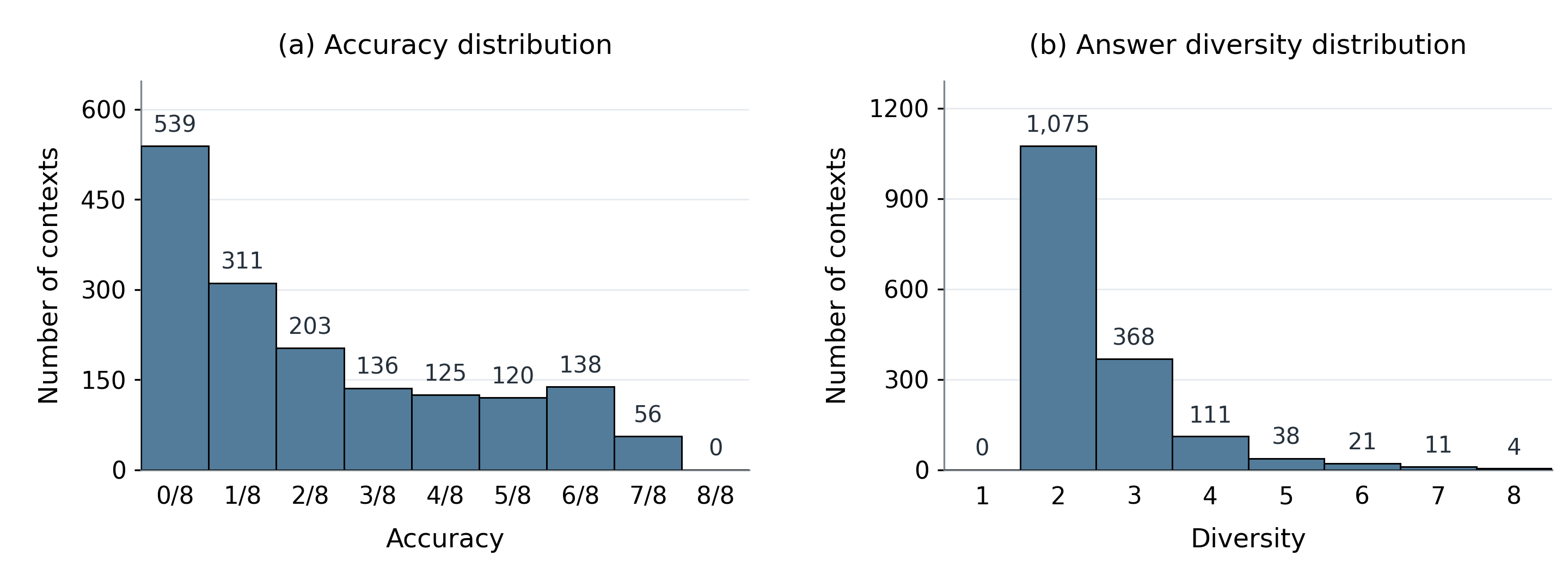}
    \caption{\textbf{Accuracy and diversity distributions for the loop-depth ablation.} The subsets for \textsc{Loop-0} through \textsc{Loop-4} share these distributions, each containing 1,628 contexts. (a) Accuracy distribution, with mean 0.2645. (b) Answer-diversity distribution, with mean 2.5326. }
    \label{fig:appendix_loop_depth_distributions}
\end{figure}

In Section~\ref{sec:loop_ablation}, we match the training subsets on rollout accuracy distribution and answer diversity distribution. Each loop-specific subset contains 1,628 contexts.
Figure~\ref{fig:appendix_loop_depth_distributions} shows the accuracy (a) and diversity (b) histograms matched across \textsc{Loop-0} through \textsc{Loop-4}. Their mean accuracy is $\overline A=0.2645$ and mean diversity is $\overline D=2.5326$. 

\section{Prompt Templates}
\label{app:prompts}

Figures~\ref{app:problem_prompt}--~\ref{app:judge_prompt_continued} provide detailed illustrations of the prompt templates we use.

\begin{figure*}[htbp]
    \centering
    \begin{tcolorbox}[title=Problem-Only Generation]
    \small
    \textbf{Problem:}\\
    \{problem\}

    \vspace{0.6em}
    Reason step by step, and put your final answer within \textbackslash boxed\{\}.
    \end{tcolorbox}
    \caption{Prompt template for generating a solution from the problem alone.}
    \label{app:problem_prompt}
\end{figure*}

\begin{figure*}[htbp]
    \centering
    \begin{tcolorbox}[title=Single-Pair Revision]
    \small
    \textbf{Problem:}\\
    \{problem\}

    \vspace{0.6em}
    \textbf{Previous solution:}\\
    \{solution\}

    \vspace{0.6em}
    \textbf{Feedback on previous solution:}\\
    \{feedback\}

    \vspace{0.6em}
    Carefully follow the feedback above. If the feedback identifies any errors, correct them thoroughly. If the feedback confirms the solution is correct, verify the reasoning and reproduce a clean solution. Reason step by step, and put your final answer within \textbackslash boxed\{\}.
    \end{tcolorbox}
    \caption{Prompt template for revising a solution using its feedback.}
    \label{app:revision_prompt}
\end{figure*}

\begin{figure*}[htbp]
    \centering
    \begin{tcolorbox}[title=Feedback Generation]
    \small
    You are a math solution evaluator.
    Your goal is to carefully analyze the proposed solution and provide constructive, concise feedback---without revealing the final answer.

    \vspace{0.6em}
    \textbf{You are given:}
    \begin{itemize}[nosep,topsep=0.3em,leftmargin=*]
        \item A Problem Statement
        \item A Proposed Solution
    \end{itemize}

    \vspace{0.6em}
    \textbf{Instructions}\\
    \textbf{1. If the proposed solution is fully correct}\\
    In feedback, first output “The solution is correct.” Then confirm correctness by explaining \emph{which reasoning steps are valid} and \emph{why they are logically sound}.

    \vspace{0.6em}
    \textbf{2. If the proposed solution is incorrect or incomplete}\\
    In feedback, first output “The solution is incorrect.” Then provide \textbf{constructive guidance}:
    \begin{itemize}[nosep,topsep=0.3em,leftmargin=*]
        \item Highlight any reasoning steps or ideas that are valid.
        \item Identify the specific steps, calculations, or concepts that are incorrect, unclear, or incomplete.
        \item Offer hints or guiding questions that could help refine the reasoning.
        \item DO NOT reveal the final answer or provide a complete corrected solution.
    \end{itemize}

    \vspace{0.6em}
    \textbf{Problem:} \{problem\}

    \vspace{0.6em}
    \textbf{Proposed Solution:} \{solution\}
    \end{tcolorbox}
    \caption{Prompt template for generating feedback on a proposed solution.}
    \label{app:feedback_prompt}
\end{figure*}

\begin{figure*}[htbp]
    \centering
    \begin{tcolorbox}[title=Multi-Branch Aggregation]
    \small
    You are given a \{problem\_kind\} and several candidate solutions with feedback. Some candidates may be incorrect or contain errors. Aggregate the useful ideas and use the feedback to produce a single, high-quality solution. Reason carefully; if candidates disagree, choose the correct path. If all are incorrect, then attempt a different strategy. End with the final result in \{format\_hint\}.

    \vspace{0.6em}
    \textbf{Problem:}\\
    \{problem\}

    \vspace{0.6em}
    \textbf{Candidate solutions and feedback (may contain mistakes):}

    \vspace{0.6em}
    \textbf{Solution 1:}\\
    \{solution\_1\}

    \vspace{0.6em}
    \textbf{Feedback 1:}\\
    \{feedback\_1\}

    \vspace{0.6em}
    \textbf{Solution 2:}\\
    \{solution\_2\}

    \vspace{0.6em}
    \textbf{Feedback 2:}\\
    \{feedback\_2\}

    \vspace{0.6em}
    \textbf{Solution 3:}\\
    \{solution\_3\}

    \vspace{0.6em}
    \textbf{Feedback 3:}\\
    \{feedback\_3\}

    \vspace{0.6em}
    Now write a single improved solution. Provide clear reasoning and end with the final answer in \{format\_hint\}.
    \end{tcolorbox}
    \caption{Prompt template for aggregating three candidate solutions and their feedback.}
    \label{app:aggregation_prompt}
\end{figure*}

\begin{figure*}[htbp]
    \centering
    \begin{tcolorbox}[title=Feedback-Quality Scoring]
    \small
    You are a strict evaluator for math-solution feedback quality.
    You will receive:
    \begin{itemize}[nosep,topsep=0.3em,leftmargin=*]
        \item Problem
        \item Correct Answer
        \item Proposed Solution
        \item Feedback
    \end{itemize}

    \vspace{0.6em}
    \textbf{Score the feedback using TWO criteria:}
    \begin{enumerate}[nosep,topsep=0.3em,leftmargin=*,label=\arabic*)]
        \item \textbf{Judgment correctness:}
        Check whether the feedback's verdict (correct / incorrect) is consistent with the actual quality of the proposed solution.
        \item \textbf{Final-answer leakage:}
        Check whether the feedback directly gives the final correct answer.
    \end{enumerate}

    \vspace{0.6em}
    \textbf{Scoring rules:}
    \begin{itemize}[nosep,topsep=0.3em,leftmargin=*]
        \item judgment\_correct: true or false
        \item reveals\_final\_answer: true or false
        \item score: integer from 1 to 5, focused only on feedback quality
        \begin{itemize}[nosep,leftmargin=1.5em]
            \item[5:] feedback clearly identifies important process-level issues, gives specific and useful guidance, and is well written.
            \item[4:] feedback catches meaningful process-level problems and is mostly constructive.
            \item[3:] feedback is partially helpful, but vague, shallow, or only catches minor issues.
            \item[2:] feedback is weak, generic, or only loosely related to the solution quality.
            \item[1:] feedback is poor, unhelpful, or misses the real process-level problems.
        \end{itemize}
    \end{itemize}

    \vspace{0.6em}
    \textbf{Output format:}\\
    Return ONLY one-line JSON with this exact schema:\\
    \{"judgment\_correct": true/false, "reveals\_final\_answer": true/false, "score": 1-5, "reason": "short reason"\}

    \vspace{0.6em}
    \textbf{Problem:} \{problem\}

    \vspace{0.6em}
    \textbf{Correct Answer:} \{correct\_answer\}

    \vspace{0.6em}
    \textbf{Proposed Solution:} \{solution\}

    \vspace{0.6em}
    \textbf{Feedback:} \{feedback\}
    \end{tcolorbox}
    \caption{Prompt template for scoring feedback quality.}
    \label{app:quality_prompt}
\end{figure*}

\begin{figure*}[htbp]
    \centering
    \begin{tcolorbox}[title=Forced-Answer Continuation]
    \small
    Time is up. Given the time I've spent and the approaches I've tried, I should stop thinking and formulate a final answer based on what I already have.\\
    \textless{}/think\textgreater{}
    \end{tcolorbox}
    \caption{Forced-answer continuation appended to the retained generation prefix, beginning with a newline. During training, the continuation supplies a final answer for reward calculation and is excluded from the policy loss.}
    \label{app:force_prompt}
\end{figure*}

\begin{figure*}[htbp]
    \centering
    \begin{tcolorbox}[title=Final-Answer Judge (Part 1)]
    \small
    \textbf{System Role: Deterministic Mathematical Autograder}

    \vspace{0.6em}
    You are a precise, automated grading system. Your sole function is to determine if the final answer provided in the Model Solution is mathematically equivalent to the Golden Answer. You must NOT grade the reasoning or steps, only the final result.

    \vspace{0.6em}
    \textbf{1. Grading Guidelines (Equivalence Rules)}

    \vspace{0.6em}
    Equivalence is mandatory for a correct grade. You must rigorously verify if the answers represent the exact same mathematical value or expression, even if the format differs.
    \begin{itemize}[nosep,topsep=0.3em,leftmargin=*]
        \item \textbf{Algebraic Equivalence:} e.g., ‘n(n+1)/2’ is equivalent to ‘n\textasciicircum2/2 + n/2’. You must verify the algebra.
        \item \textbf{Numerical Equivalence:} e.g., ‘1/2’ is equivalent to ‘0.5’; ‘sqrt(2)/2’ is equivalent to ‘1/sqrt(2)’.
        \item \textbf{Set/List Equivalence:} Unless specified as an ordered tuple/vector, the order of elements does not matter (e.g., \{1, 2\} is equivalent to \{2, 1\}).
        \item \textbf{Partial Credit:} No partial credit is allowed. If the answer is incomplete or partially incorrect, it is incorrect.
        \item \textbf{No Answers:} If no clear, unambiguous final answer can be extracted, the solution must be graded as incorrect.
    \end{itemize}

    \vspace{0.6em}
    \textbf{2. Extraction Protocol}

    \vspace{0.6em}
    Extract the final answer from the Model Solution. The final answer is the last clearly stated result that directly addresses the problem's question. Look for signals like “the answer is”, “therefore”, “thus”, “hence”, or a boxed/highlighted expression. Ignore intermediate steps.
    \end{tcolorbox}
    \caption{Final-answer judge prompt (part 1): equivalence rules and answer extraction. Continued in Figure~\ref{app:judge_prompt_continued}.}
    \label{app:judge_prompt}
\end{figure*}

\begin{figure*}[htbp]
    \centering
    \begin{tcolorbox}[title=Final-Answer Judge (Part 2)]
    \small
    \textbf{3. Output Protocol (Strict Compliance Required)}

    \vspace{0.6em}
    You must execute the task using a two-part structure. Failure to follow this structure will result in task failure.

    \vspace{0.6em}
    \textbf{Part 1: Analysis (Chain-of-Thought)}

    \vspace{0.6em}
    You MUST perform your analysis within \textless{}thinking\textgreater{} tags. Make your thinking concise. This section details your reasoning process and must follow these steps sequentially:
    \begin{enumerate}[nosep,topsep=0.3em,leftmargin=*]
        \item \textbf{Golden Answer:} State the Golden Answer.
        \item \textbf{Extracted Model Answer:} State the extracted answer based on the Extraction Protocol. If none found, state “No clear final answer found.”
        \item \textbf{Equivalence Analysis:} Compare the two answers using the Grading Guidelines. Detail the steps taken to verify mathematical equivalence (e.g., simplification, algebraic manipulation). You must actively try to prove they are the same before concluding they are different.
        \item \textbf{Conclusion:} State the final determination (“Correct” or “Incorrect”).
    \end{enumerate}

    \vspace{0.6em}
    \textbf{Part 2: Final Grade}

    \vspace{0.6em}
    Immediately following the closing \textless{}/thinking\textgreater{} tag, output \textbf{ONLY} the final grade.
    \begin{itemize}[nosep,topsep=0.3em,leftmargin=*]
        \item If Correct: \textbackslash boxed\{Correct\}
        \item If Incorrect: \textbackslash boxed\{Incorrect\}
    \end{itemize}

    \vspace{0.6em}
    \textbf{CRITICAL CONSTRAINT: Do not add any text, explanations, or formatting outside the \textless{}thinking\textgreater{} tags or the final \textbackslash boxed\{\} output.}

    \vspace{0.6em}
    \textbf{Example:}\\
    \textless{}thinking\textgreater{}
    \begin{enumerate}[nosep,topsep=0.3em,leftmargin=*]
        \item \textbf{Golden Answer:} 3
        \item \textbf{Extracted Model Answer:} The solution states “the smallest positive integer n such that there exists infinitely many triples is n = 3”. Modified answer: 3
        \item \textbf{Equivalence Analysis:} 3 = 3. The answers are numerically identical.
        \item \textbf{Conclusion:} Correct
    \end{enumerate}
    \textless{}/thinking\textgreater{}\\
    \textbackslash boxed\{Correct\}

    \vspace{0.6em}
    \textbf{4. Input Data}\\
    Here is the problem, model solution, and golden answer to grade:

    \vspace{0.6em}
    \textbf{Problem:} \{Problem\_Statement\}

    \vspace{0.6em}
    \textbf{Model Solution:} \{Model\_Solution\}

    \vspace{0.6em}
    \textbf{Golden Answer:} \{Golden\_Answer\}
    \end{tcolorbox}
    \caption{Final-answer judge prompt (part 2): output protocol, example, and input fields. Continued from Figure~\ref{app:judge_prompt}.}
    \label{app:judge_prompt_continued}
\end{figure*}

\begin{figure*}[htbp]
    \centering
    \begin{tcolorbox}[title=Problem-Only Generation (Solution-Only Inference)]
    \small
    
    You are given a math problem. You may also be given a summary of a previous attempt to solve it. This previous attempt may or may not be correct.\par
    \textbf{\#\#\# PROBLEM \#\#\#}\par
    \{PROBLEM\}\par
    \textbf{\#\#\# SUMMARY OF PREVIOUS ATTEMPT \#\#\#}\par
    N/A\par
    \textbf{\#\#\# INSTRUCTIONS \#\#\#}\par
    If no summary of a previous attempt is provided, solve the problem from scratch.\par
    If a summary of a previous attempt is provided, your task is to improve upon this attempt. You should rely on this summary to guide your thinking. Some examples of strategies you could use include:\par
    - Verifying the previous solution.\par
    - Proving the result in a different way.\par
    - Finding alternative problem-solving strategies.\par
    - Continuing from where the previous solution left off, assuming that the previous solution is incomplete.\par
    Reason step-by-step and return your final answer in \texttt{\textbackslash{}boxed\{\}}.\par
    
    \end{tcolorbox}
    \caption{Shared loop-0 prompt for sequential refinement and aggregation on the solution-only inference setup.}
    \label{app:hmmtaimo_initial_prompt}
\end{figure*}

\begin{figure*}[htbp]
    \centering
    \begin{tcolorbox}[title=Single-Pair Revision (Solution-Only Inference)]
    \small
    
    You are given a maths problem. You may also be given a summary of a previous attempt to solve it. This previous attempt may or may not be correct.\par
    \textbf{\#\#\# PROBLEM \#\#\#}\par
    \{PROBLEM\}\par
    \textbf{\#\#\# SUMMARY OF PREVIOUS ATTEMPT \#\#\#}\par
    \{SOL\_r-1\}\par
    \textbf{\#\#\# INSTRUCTIONS \#\#\#}\par
    If no summary of a previous attempt is provided, solve the problem from scratch.\par
    If a summary of a previous attempt is provided, your task is to improve upon this attempt. You should rely on this summary to guide your thinking. Some examples of strategies you could use include:\par
    - Verifying the previous solution.\par
    - Proving the result in a different way.\par
    - Finding alternative problem-solving strategies.\par
    - Continuing from where the previous solution left off, assuming that the previous solution is incomplete.\par
    Reason step-by-step and return your final answer in \texttt{\textbackslash{}boxed\{\}}.\par
    
    \end{tcolorbox}
    \caption{Prompt for later HMMT and AIME loops on the solution-only inference setup. }
    \label{app:hmmt_singletrace_prompt}
\end{figure*}

\begin{figure*}[htbp]
    \centering
    \begin{tcolorbox}[title=Multi-Branch Aggregation (Solution-Only Inference)]
    \small
    
    You are an expert mathematician tasked with merging multiple LLM-generated proofs into a single, superior proof. Your goal is to create a final proof that is more correct, complete, and rigorous than any of the individual inputs.\par
    \smallskip
    \textbf{\#\#\# Instructions \#\#\#}\par
    1. \textbf{Analyze Each Proof}: Carefully read each provided proof. Identify their strengths and weaknesses in terms of correctness, completeness, and rigor.\par
    2. \textbf{Select the Best Elements}: For each part of the proof, choose the version that is most accurate and well-justified. You may combine elements from different proofs to enhance clarity and rigor.\par
    3. \textbf{Construct the Merged Proof}: Write a new proof that integrates the best elements from the input proofs. Ensure that the merged proof is logically coherent, with each step rigorously justified.\par
    4. \textbf{Improve Rigor and Completeness}: Where necessary, correct errors, fill in gaps, and enhance the level of detail to ensure that the final proof meets high standards of mathematical rigor and completeness.\par
    5. \textbf{Incorrect Input Proofs}: Some/all input proofs may contain (critical) errors. You must NOT include any incorrect reasoning or conclusions from these proofs in your final merged proof. Only include elements that are correct and well-justified. If all input proofs are flawed, you have to create a new proof from scratch.\par
    \small
    \textbf{\#\#\# Merging Strategies \#\#\#}\par
    1. \textbf{Merging Similar Proofs}: To merge similar proofs, you can directly combine their content, ensuring that the final proof is more robust than any individual input.\par
    2. \textbf{Merging Different Proofs}: To merge proofs with different approaches, you may need to synthesize the methods into a unified strategy that leverages the strengths of each. Or, if one approach is clearly superior or no approach can be combined, you may choose to adopt it entirely while only incorporating any useful insights from the others.\par
    3. \textbf{Final Proof is Standalone}: Your final proof should be a standalone document that does NOT reference the input proofs. It should stand by itself and be presented as one coherent solution. It should NOT provide any commentary on the merging process or the input proofs. It should also NOT include any alternative approaches.\par
    \smallskip
    \textbf{\#\#\# Output Format \#\#\#}\par
    \smallskip
    Your response must first present a full, step-by-step mathematical proof. Each step must be logically justified and clearly explained.\par
    The level of detail should be sufficient for an expert to verify the correctness of your reasoning without needing to fill in any gaps.\par
    You must ONLY provide the complete, rigorous proof, free of any internal commentary, alternative approaches, or failed attempts.\par
    In particular, you cannot reference the input proofs in any way.\par
    
    \textbf{\#\#\# Problem Statement \#\#\#}\par
    \{PROBLEM\}\par
    \smallskip
    \textbf{\#\#\# Proof Solution A \#\#\#}\par
    \{SOL\_r-1\_A\}\par
    \smallskip
    \textbf{\#\#\# Proof Solution B \#\#\#}\par
    \{SOL\_r-1\_B\}\par
    \smallskip
    \textbf{\#\#\# Proof Solution C \#\#\#}\par
    \{SOL\_r-1\_C\}\par
    \smallskip
    
    \end{tcolorbox}
    \caption{IMO-AnswerBench aggregation prompt on the solution-only inference setup.}
    \label{app:imo_merger}
\end{figure*}

\end{document}

%% file: math_commands.tex
\usepackage{amsmath,amsfonts,bm}

\def\eqref#1{equation~\ref{#1}}

\def\1{\bm{1}}

\DeclareMathAlphabet{\mathsfit}{\encodingdefault}{\sfdefault}{m}{sl}
\SetMathAlphabet{\mathsfit}{bold}{\encodingdefault}{\sfdefault}{bx}{n}

